\documentclass[10pt,twocolumn,letterpaper]{article}
\PassOptionsToPackage{table}{xcolor}

\usepackage[pagenumbers]{cvpr}      
\definecolor{cvprblue}{rgb}{0.21,0.49,0.74}
\usepackage[pagebackref,breaklinks,colorlinks,allcolors=cvprblue]{hyperref}

\def\confName{CVPR}
\def\confYear{2027}

\title{Nav2Manip: Bridging Long-Horizon Navigation and \\ Physical Manipulation with a Unified Model}

\usepackage[T1]{fontenc}
\usepackage{times}
\usepackage{amsmath}
\usepackage{amssymb}
\usepackage{mathtools}
\usepackage{bm}
\usepackage{dsfont}
\usepackage{esvect}
\usepackage{stmaryrd}
\usepackage{systeme}
\usepackage{orcidlink}

\usepackage{graphicx}
\usepackage{subcaption}
\usepackage[font={small}]{caption}
\usepackage[export]{adjustbox}
\usepackage{array}
\usepackage{booktabs}
\usepackage{multirow}
\usepackage{makecell}
\usepackage{float}

\usepackage{enumitem}
\usepackage[normalem]{ulem}
\usepackage{soul}
\usepackage{xspace}
\usepackage{url}
\usepackage[nolist]{acronym}

\usepackage[most]{tcolorbox}
\usepackage{listings}
\usepackage{wrapfig}

\usepackage{tikz}
\usetikzlibrary{tikzmark}
\usetikzlibrary{calc}

\usepackage{outline}
\usepackage{siunitx}
\usepackage{stackengine}
\usepackage{scalerel}
\usepackage{booktabs}
\usepackage{amssymb}
\usepackage{makecell}
\usepackage[table]{xcolor}
\usepackage{bm}
\usepackage{booktabs}
\usepackage{multirow}
\usepackage{tabularx}
\usepackage[table]{xcolor}
\usepackage{array}

\usepackage{cuted}
\usepackage{capt-of}
\usepackage{pifont}

\usepackage{booktabs}
\usepackage{array}
\usepackage{threeparttable}
\newcommand{\ours}{Nav2Manip\xspace}
\newcommand{\bench}{Nav2Manip-Bench\xspace}

\newcommand{\projecturl}{https://pku-epic.github.io/Nav2Manip-Web/}

\makeatletter
\patchcmd{\@maketitle}{\vskip .375in}{\vskip .25in}{}{}
\patchcmd{\@maketitle}{\vspace*{12pt}}{\vspace*{6pt}}{}{}
\patchcmd{\@maketitle}{\vspace*{24pt}}{\vspace*{12pt}}{}{}
\makeatother

\renewcommand{\footnoterule}{%
    \kern-3pt
    \hrule width\columnwidth height0.4pt
    \kern2.6pt
}

\author{%
    \begin{minipage}{\dimexpr\textwidth-2\tabcolsep\relax}
    \centering
    \fontsize{11}{14}\selectfont
    \textbf{Jiahang Liu}\textsuperscript{1,3,*}\quad
    \textbf{Tianyu Xu}\textsuperscript{1,3,*}\quad
    \textbf{Wenbo Cui}\textsuperscript{3,*}\quad
    \textbf{Renshuo Chi}\textsuperscript{1,2,*}\quad
    \textbf{Zhiyong Wang}\textsuperscript{3}\\[2pt]
    \textbf{Lu Yue}\textsuperscript{1,3}\quad
    \textbf{Minghan Li}\textsuperscript{3}\quad
    \textbf{Jiawei Chen}\textsuperscript{1,3}\quad
    \textbf{Ruochen Xu}\textsuperscript{3,\ensuremath{\dagger}}\quad
    \textbf{Zhizheng Zhang}\textsuperscript{3,\ensuremath{\dagger}}\quad
    \textbf{He Wang}\textsuperscript{1,3,\ensuremath{\dagger}}\\[5pt]
    {\normalsize
    \textsuperscript{1}Peking University\qquad
    \textsuperscript{2}Tsinghua University\qquad
    \textsuperscript{3}Galbot}\\[3pt]
    {\small\strut\textbf{Project page:}%
    \ifdefempty{\projecturl}{}{~\expandafter\url\expandafter{\projecturl}}}
    \end{minipage}%
    {%
    \thanks{\hspace{0.3em}Equal Contribution.\quad
    \textsuperscript{\ensuremath{\dagger}}\hspace{0.3em}Equal Advising.}}%
}

\begin{document}
\maketitle
\begin{strip}
    \vspace{-15mm}
    \centering
    \includegraphics[width=\textwidth]{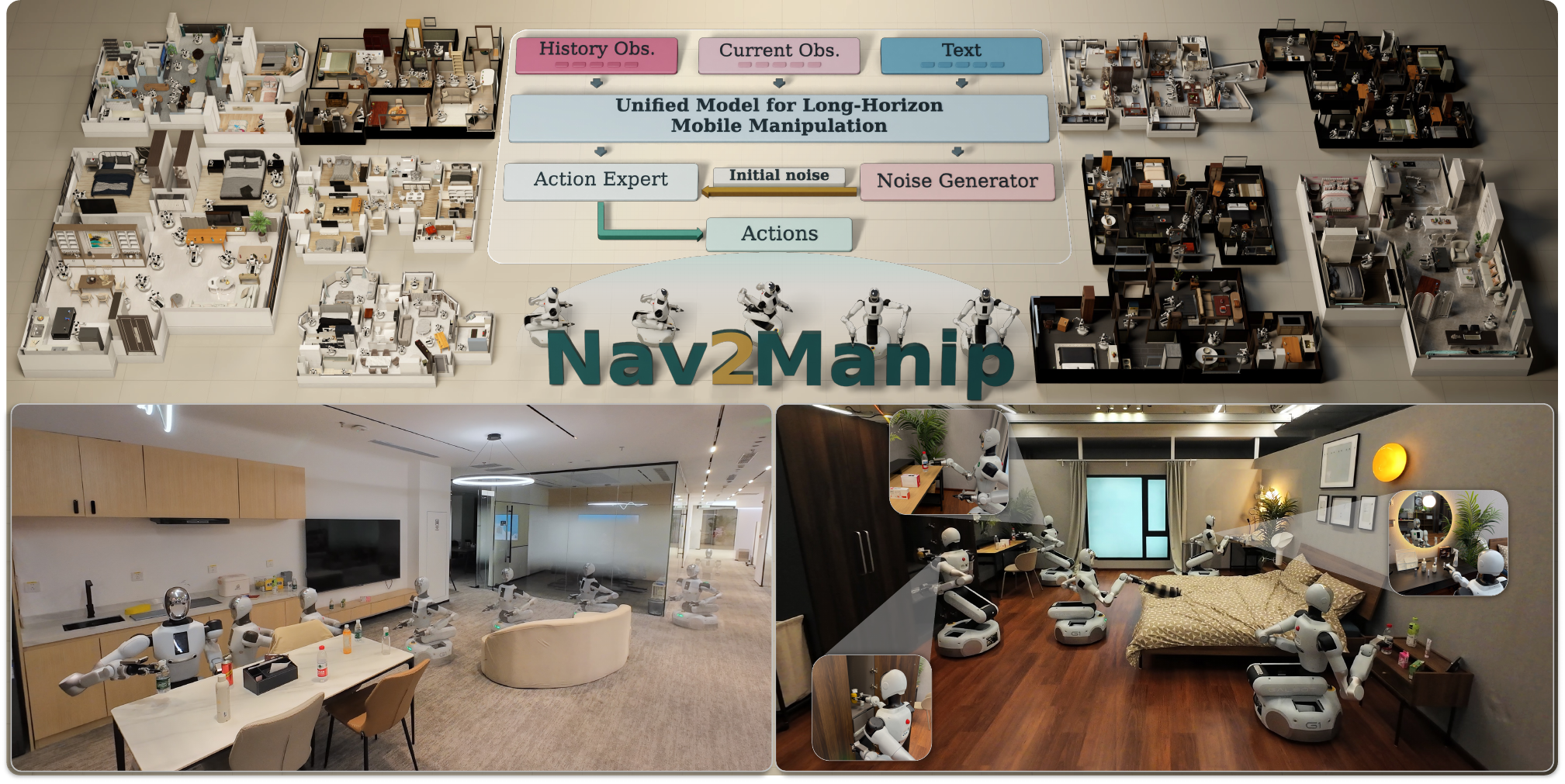}
    \captionof{figure}{
        \textbf{Nav2Manip enables language-guided long-horizon navigation and physical grasping with a unified policy trained in simulation and transferred zero-shot to real-world environments.} 
    }
    \label{fig:teaser}
\end{strip}
\begin{abstract}

General-purpose household robots are expected to follow language instructions across rooms, integrating long-horizon navigation with precise object interaction.
However, the separation of navigation and manipulation introduces brittle execution handoffs, hindering reliable mobile manipulation and scalable learning from heterogeneous embodied data.
We introduce \ours, to our knowledge the first unified model for Vision-Language Navigation and Manipulation (VLNM) that continuously follows route-level language instructions from long-horizon navigation across rooms through physical grasping, with zero-shot sim-to-real transfer.
To reconcile the conflicting memory demands of navigation and manipulation, we introduce Asymmetric Temporal Memory, which channels historical context through current representations to guide action generation.
Correlation-Aware Noise Forcing facilitates coordinated whole-body action generation by learning an observation-conditioned, full-covariance Gaussian source for flow matching.
We establish \bench, a benchmark requiring robots to navigate to designated locations and physically grasp target objects under natural-language guidance. 
Trained on only simulated data, \ours improves Success Rate by 18.8 percentage points over the baseline on \bench and successfully transfers to physical robots without real-world fine-tuning.
We will release the benchmark, the data and the model.

\end{abstract}
    
\vspace{-5mm}
\section{Introduction}
\label{sec:intro}

Real-world household applications of embodied AI require robots to complete tasks spanning long-horizon cross-room navigation and fine-grained manipulation while continuously following natural language instructions~\cite{shridhar2020alfred, li2023behavior1k, yenamandra2023homerobot, shah2025bumble, intelligence2025pi_}. Such tasks couple long-range navigation with manipulation, requiring robots to interpret route and target descriptions as observations change and to align navigation with subsequent manipulation requirements. The approach paths and base poses selected during navigation directly affect target reachability for subsequent manipulation, while manipulation-specific approach and collision-avoidance requirements in turn constrain navigation decisions~\cite{zhang2025momakitchen,qin2025aprr}. We refer to this setting as Vision-Language Navigation and Manipulation (VLNM). VLNM therefore requires a unified, continuous decision-making process that coordinates language understanding, navigation, and manipulation.
However, existing research often formulates long-horizon navigation and manipulation as separate learning problems, relying on modular policy composition for overall task execution~\cite{saha2022modular, gu2023m3, yenamandra2023homerobot, liu2024okrobot, shah2025bumble, mohammadi2025more}. This separation makes coordination highly dependent on interfaces between stages, complicating the optimization of navigation decisions under downstream manipulation constraints. Base poses selected during navigation may not satisfy the reachability and collision-avoidance requirements of subsequent manipulation~\cite{gu2023m3}, while these requirements remain difficult to incorporate directly into navigation policy learning. Meanwhile, long-horizon instruction following requires robots to continually interpret route and target descriptions and use environmental observations and task progress to assess how instructions are being executed~\cite{zhong2025robotronnav,koo2026hamlet,torne2026mem}. This requires navigation and manipulation policies to share context across execution stages and maintain a consistent interpretation of the instructions and task state. A key challenge is therefore to develop a unified policy that coordinates long-horizon navigation and precise manipulation while interpreting and executing instructions throughout the task.

In this work, we propose a unified vision-language-action (VLA) framework for VLNM, enabling a single policy to perform extended navigation and physical manipulation without switching between separate policies.
To support policy training and evaluation, we further develop the \ours{} simulator, which integrates instruction-guided long-horizon navigation with physically simulated grasping in a single continuous task, enabling scalable trajectory collection across 320 household scenes, over 200 support platforms, and over 500 graspable objects.
On top of it, we build \bench, which evaluates navigation, target identification among distractors, and grasping as one task through 1,600 carefully designed episodes in 40 scenes, spanning short- and long-horizon tracks and seen and unseen splits.
The overall design and real-world capabilities of \ours are summarized in~\Cref{fig:teaser}.


However, simply combining navigation and manipulation data for joint training does not fully address their distinct temporal dependencies and action characteristics. First, long-horizon navigation requires historical observations to track task progress and follow language instructions~\cite{zhang2024uni,zhang2026embodied,wei2026streamvln,zhang2025mapnav}, whereas fine-grained manipulation relies heavily on current visual observations~\cite{pi0,kim2024openvla,intelligence2025pi_,nvidia2025gr00tn16}. Naively incorporating extensive history can lead policies to exploit spurious temporal correlations, degrading manipulation performance~\cite{koo2026hamlet, jang2025contextvla, mark2026bpp}. To address this, we first introduce an  \textbf{Asymmetric Temporal Memory (ATM)} that incorporates temporal embeddings into visual tokens and selectively integrates historical information while preserving current-frame information for precise manipulation.
Second, the actions of the mobile base and upper-body manipulator are heterogeneous yet coordinated~\cite{zhu2026geohat,chen2026mopa}. However, flow-matching policies typically start from factorized Gaussian noise, leaving all cross-dimensional coordination to be learned by the flow network. We therefore introduce \textbf{Correlation-Aware Noise Forcing (CANF)}, which predicts an observation-conditioned full-covariance Gaussian source distribution to model dependencies across action dimensions within a shared action generation framework.
We further evaluate our model on \bench and RoboCasa365~\cite{nasiriany2026robocasa365}, and conduct zero-shot real-world experiments to validate the effectiveness of our design and its sim-to-real transfer capability.

Our contributions are summarized as follows:



$\bullet$ \textbf{Unified VLNM Model.} We develop a unified VLA policy for instruction-guided long-horizon navigation and physical grasping without switching between separate policies. We further demonstrate zero-shot sim-to-real transfer, enabling robots to flexibly follow diverse instructions.


$\bullet$ \textbf{Benchmark.} We introduce \bench, a simulation benchmark for VLNM, featuring 1,600 designed episodes in 40 scenes across short- and long-horizon tracks and seen and unseen splits, which integrate navigation with physically simulated grasping in a single continuous task.

$\bullet$ \textbf{Heterogeneity-Aware Policy Design.} We introduce Asymmetric Temporal Memory (ATM) to balance the distinct temporal dependencies of navigation and manipulation and Correlation-Aware Noise Forcing (CANF) to capture observation-conditioned correlations across action dimensions through full-covariance Gaussian modeling.


\begin{figure*}[thpb]
  \centering
  \includegraphics[width=1.\textwidth]{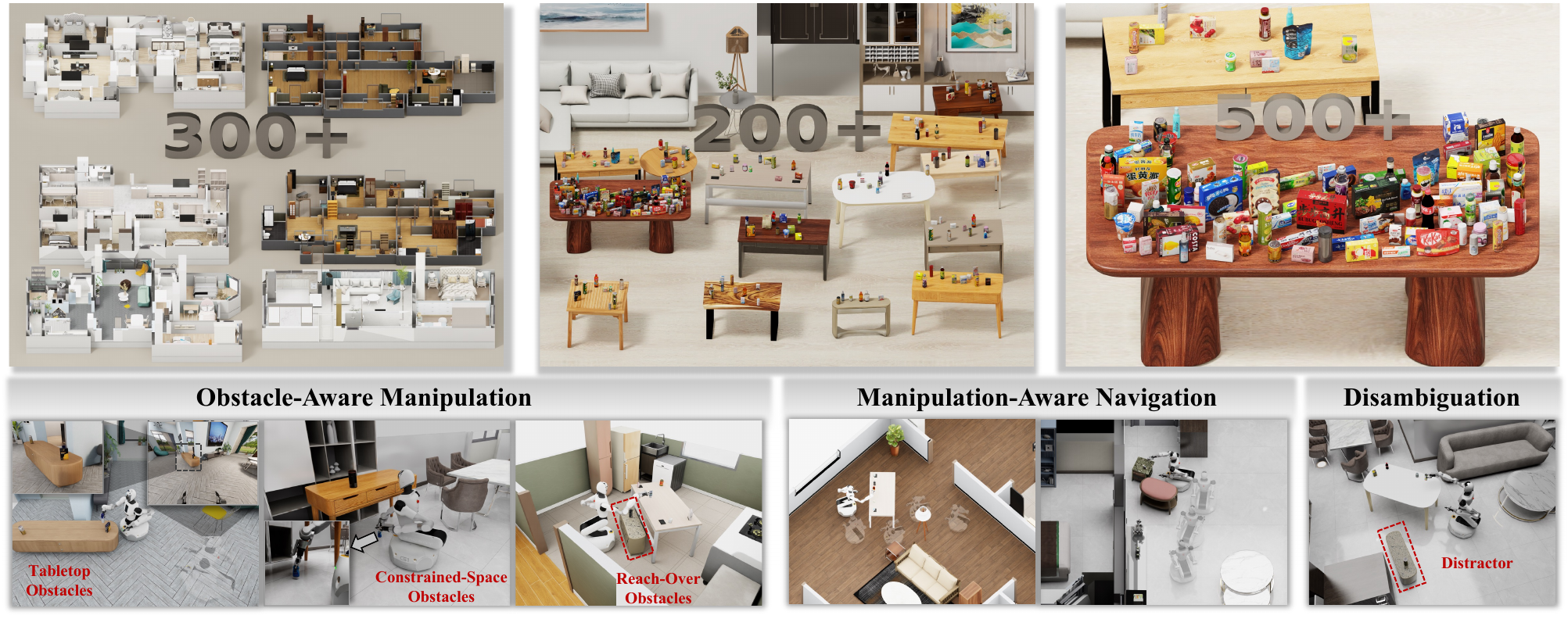}
  \caption{
    \textbf{Assets and task examples of \bench.} \bench provides diverse scenes, support platforms, and objects for evaluating obstacle-aware manipulation, manipulation-aware navigation, and target disambiguation.
  }
  \label{fig:simulator}
  
\end{figure*}

$\bullet$ \textbf{Extensive Evaluation and Zero-Shot Transfer.} Our policy achieves 42.1\% average Success Rate (SR) on \bench and 32.9\% SR on RoboCasa365. Furthermore, it achieves 58\% success in 100 zero-shot real-world trials in four indoor scenarios.

\section{Related Work}
\label{sec:related_work}

\subsection{Mobile Manipulation}
\label{sec:related_model}

Existing mobile manipulation approaches span modular planning and learning-based whole-body control. 
Modular systems such as MoViLan~\cite{saha2022modular}, HomeRobot~\cite{yenamandra2023homerobot}, and BUMBLE~\cite{shah2025bumble} coordinate navigation and manipulation through specialized skills, while 3D Interaction Chains~\cite{zhangjoint} and MoManipVLA~\cite{wu2025momanipvla} explore joint planning and VLA-based control.
Learning-based approaches, including Mobile ALOHA~\cite{fu2024mobile}, WB-VIMA~\cite{jiang2025behavior}, and AC-DiT~\cite{chen2026ac}, further advance integrated mobile manipulation and coordinated whole-body action generation.

Recent generalist VLAs further advance the learning of diverse robotic capabilities. $\pi_{0.5}$~\cite{intelligence2025pi_} demonstrates long-horizon household manipulation and open-world generalization through heterogeneous co-training. 
OneVLA~\cite{zhang2026onevla} explores unified navigation and manipulation within a shared action framework, while UniWAM~\cite{chen2026uniwam} integrates physical reasoning, visual generation, and action prediction for generalist robotic learning.
Complementing these advances, our work focuses on unified instruction-guided long-horizon navigation and physical grasping, addressing heterogeneous temporal dependencies and action characteristics through Asymmetric Temporal Memory and Correlation-Aware Noise Forcing. 

\subsection{Mobile Manipulation Benchmarks}
\label{sec:related_benchmark}

Existing mobile manipulation benchmarks emphasize complementary aspects of navigation and physical interaction. ALFRED~\cite{shridhar2020alfred} pairs household tasks with natural-language instructions but abstracts navigation and object interaction into discrete high-level actions, while BEHAVIOR-1K~\cite{li2023behavior1k} defines 1,000 everyday activities with realistic physics simulation in diverse household scenes. HomeRobot OVMM~\cite{yenamandra2023homerobot} evaluates open-vocabulary object search and rearrangement across multi-room environments. LaNMP~\cite{jaafar2024lanmp} and LAMBDA~\cite{jaafar2025lambda} explore language-conditioned long-horizon mobile manipulation, emphasizing diverse demonstrations and data-efficient learning. More recently, RMMBench~\cite{li2026rmmbench} introduces a broad suite of navigation-manipulation tasks for evaluating embodied reasoning and spatial understanding.

In parallel, benchmarks such as ManiSkill-HAB~\cite{shukla2025maniskill} emphasize physically grounded manipulation and low-level robot control, while RoboCasa365~\cite{nasiriany2026robocasa365} provides diverse household tasks and large-scale demonstrations for generalist policy learning. \bench focuses on the integration of instruction-guided long-range navigation, distractor-rich target identification, and physically simulated grasping, providing systematic evaluation of complete navigation-to-grasp tasks.

\begin{figure*}[thpb]
  \centering
  \includegraphics[width=1.\textwidth]{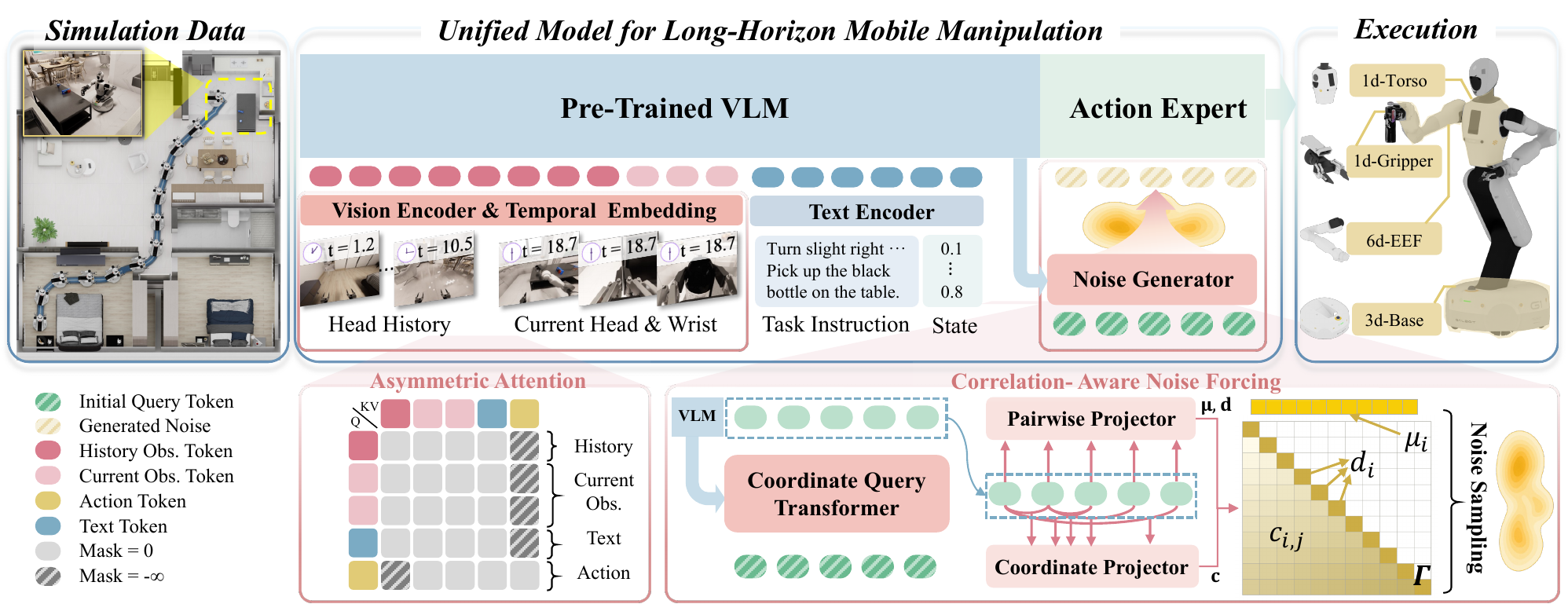}
  \caption{
    \textbf{Overview of \ours.} Asymmetric Temporal Memory preserves navigation context while limiting historical interference, and Correlation-Aware Noise Forcing predicts a correlated Gaussian source enabling coordinated whole-body action generation.
  }
  \label{fig:method}
  
\end{figure*}
\section{Problem Setup}
\label{sec:problem_setup}

We formalize Vision-Language Navigation and Manipulation (VLNM), which unifies long-horizon vision-language navigation (VLN) and mobile manipulation. In this setting, a robot must follow language instructions to understand spatial relationships and navigate across multiple rooms in complex indoor environments to reach designated target regions. Meanwhile, the robot must identify target objects from visual observations, adjust its base position and orientation, and coordinate its torso, manipulator, and gripper to perform precise physical interactions. Unlike conventional VLN tasks that primarily focus on language-guided path following, VLNM further requires physical interaction with the environment. Compared with local mobile manipulation tasks, VLNM additionally demands long-horizon navigation across rooms and sustained understanding of language instructions. Therefore, a key challenge in VLNM is to jointly accommodate long-horizon navigation and fine-grained physical manipulation within a unified policy.

Specifically, at each timestep $t$, the robot receives a natural-language instruction $\ell$, current multi-view visual observations $o_t$, proprioceptive states $s_t$, and historical visual observations $\mathcal{H}_t$. Based on these inputs, we aim to learn a unified policy $\pi_\Theta$ that continuously interprets the task instruction throughout long-horizon navigation and local physical manipulation, and predicts a sequence of whole-body actions over the next $H$ timesteps:
\begin{equation}
    A_t \sim \pi_\Theta
    \left(
        \cdot \mid \ell, o_t, s_t, \mathcal{H}_t
    \right),
\end{equation}
where
\begin{equation}
    A_t = (a_t, \ldots, a_{t+H-1})
    \in \mathbb{R}^{H \times D}.
\end{equation}

For the mobile manipulator considered in this work, each action $a_t \in \mathbb{R}^{D}$ consists of $D=11$ dimensions, including 6-DoF end-effector pose increments, gripper control, 3-DoF mobile-base motion increments, and a torso height target. 

\section{Simulator}
\label{sec:sim}

\subsection{\ours Data Collection}
\label{sec:sim_data}

\begin{figure*}[htpb]
  \centering
  \includegraphics[width=1.\textwidth]{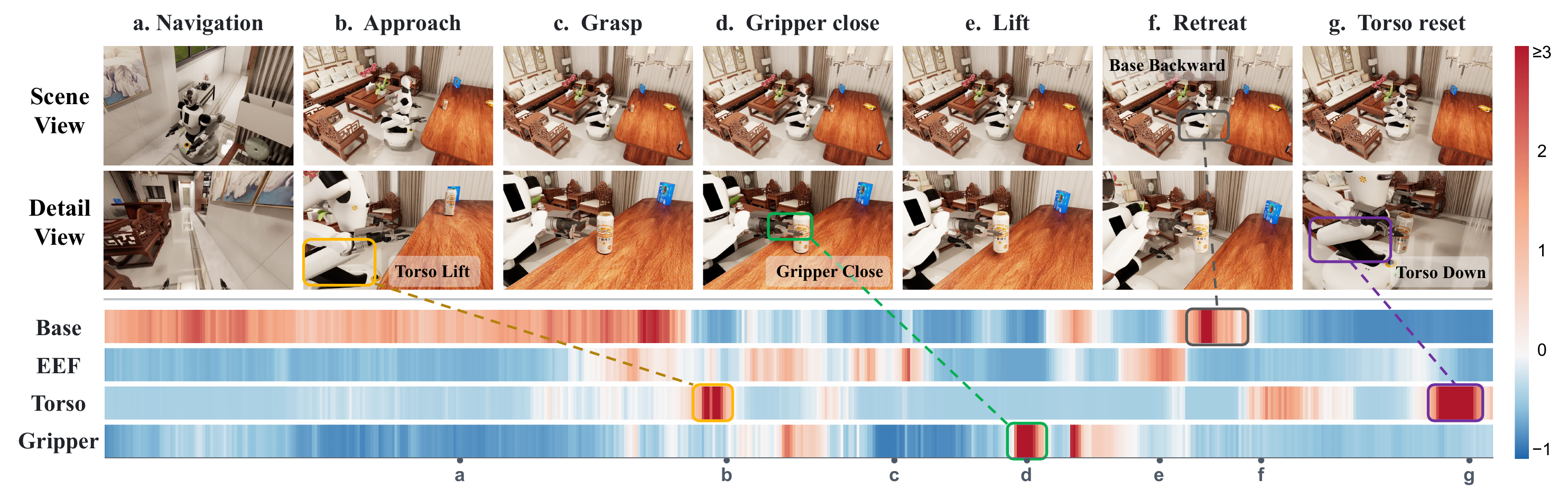}
  \caption{
    \textbf{Visualization of observation attention in CANF.}
The top rows show key stages of a VLNM episode, while the bottom heatmaps visualize the attention scores of action-coordinate queries for the base, end-effector, torso, and gripper.
  }
  \label{fig:attention}
  
\end{figure*}

We develop \ours, a simulator for Vision-Language Navigation and Manipulation (VLNM), integrating MuJoCo~\cite{todorov2012mujoco} for physical interaction and collision detection with Isaac Sim~\cite{nvidia_isaacsim} for photorealistic rendering. The simulated Galbot G1 features an omnidirectional base, an adjustable torso, and two arms with grippers (the right arm is used for grasping), equipped with head- and wrist-mounted cameras for visual observations. Our asset collection comprises 320 household scenes, over 200 support platforms (\eg, tables, cabinets, nightstands, and stools), and over 500 graspable objects, enabling diverse mobile manipulation scenarios.

We collect short- and long-horizon demonstrations using a planning-based expert that jointly considers navigation, grasp-feasible base-pose selection, and manipulation. Short-horizon demonstrations focus on local positioning and grasping, while long-horizon demonstrations additionally require instruction-guided navigation across rooms. We diversify the data through variations in task layouts, target objects, and recovery trajectories following end-effector perturbations or target changes. Each demonstration provides synchronized observations, robot states, actions, and language annotations.
Further implementation details are provided in the supplementary material.

\subsection{\bench}
\label{sec:bench}

Based on the \ours simulator, we construct \bench to systematically evaluate VLNM across different task horizons and scene generalization settings. The benchmark comprises 1,600 episodes, equally divided into short-, long-horizon tracks and seen, unseen splits, yielding 400 episodes per combination. Each episode is paired with Fine and Coarse instructions. The seen and unseen splits each contain 20 scenes, with the latter excluded from training.

To further assess performance under challenging geometric and semantic conditions, we introduce three diagnostic task categories, as illustrated in~\Cref{fig:simulator}.
\textbf{\textit{Obstacle-Aware Manipulation}} evaluates collision-aware grasping under tabletop, constrained-space, and reach-over obstacles.
\textbf{\textit{Manipulation-Aware Navigation}} assesses grasp-feasible base-pose selection through detour-to-grasp and repositioning tasks.
\textbf{\textit{Disambiguation}} evaluates target identification among visually or semantically similar distractors.
Categories may overlap, and task feasibility is validated through expert execution or static feasibility checks.

We evaluate policies in closed loop, requiring successful target grasping and return to the designated rest pose. We report Success Rate (SR), which excludes task completions with prohibited collisions or object disturbances, across all four splits and their averages under Fine and Coarse instructions. We additionally report an overall completion rate (CR) in the supplementary material, which measures task completion regardless of violations.  
See the supplementary material for more details.

\section{Method}
\label{sec:method}



\subsection{Overview}

As illustrated in~\Cref{fig:method}, our policy takes natural-language instructions, current visual observations, and proprioceptive states as inputs, augmented with historical observations for long-horizon instruction following. To address the heterogeneous temporal demands of navigation and manipulation, Asymmetric Temporal Memory (ATM) incorporates relative-time embeddings into compressed historical visual tokens~\cite{chen2021hamt,koo2026hamlet,gao2026gmp}  and employs asymmetric attention to regulate their access during action generation. The VLM prefill processes these multimodal inputs into contextualized representations, whose key-value cache conditions the action expert. To coordinate whole-body movements, Correlation-Aware Noise Forcing (CANF) predicts an observation-conditioned full-covariance Gaussian source for correlated noise initialization. Conditioned on the key-value (KV) cache and sampled noise, the flow-matching action expert~\cite{pi0,jiang2025streaming} generates 11-dimensional action sequences comprising end-effector motion, gripper control, mobile-base motion, and torso height.

\subsection{Asymmetric Temporal Memory}
\label{sec:temporal_memory}

In Vision-Language Navigation and Manipulation (VLNM), navigation and manipulation exhibit heterogeneous memory dependencies.
Directly exposing the action expert to extensive history can lead it to exploit spurious temporal correlations rather than current observations, degrading manipulation performance.
To address this, we introduce Asymmetric Temporal Memory (ATM), which integrates time-aware historical visual tokens through asymmetric attention.


\paragraph{Time-aware visual memory.}
We uniformly sample up to $N$ historical head-camera observations from the current episode. For each observation $I_i$ at time $t_i$, we define its clipped relative age as $\bar{\Delta t}_i = \min(t-t_i, T_{\max})$. To capture temporal dependencies at multiple scales, we construct $L$ logarithmically spaced periods:
\begin{equation}
    T_k=T_{\min}
    \left(T_{\max}/{T_{\min}}\right)^{k/(L-1)},
    \quad k=0,\ldots,L-1.
    \label{eq:time_periods}
\end{equation}
The time encoder input combines sinusoidal features at these
periods with normalized linear and logarithmic age:
\begin{equation}
    \gamma(\Delta t_i)=
    \begin{bmatrix}
        \bar{\Delta t}_i/T_{\max} \\
        \log(1+\bar{\Delta t}_i)/\log(1+T_{\max}) \\
        \left[\sin(2\pi\bar{\Delta t}_i/T_k)\right]_{k=0}^{L-1} \\[4pt]
        \left[\cos(2\pi\bar{\Delta t}_i/T_k)\right]_{k=0}^{L-1}
    \end{bmatrix}.
    \label{eq:time_input_features}
\end{equation}
The sinusoidal components encode elapsed time at multiple scales, while the linear and logarithmic components provide explicit non-periodic representations of temporal distance~\cite{kazemi2019time2vec,tancik2020fourier}.
Then a simple adaptor maps these features into the visual token embedding space, producing $e_{\mathrm{time}}(\Delta t_i)$.
Detailed settings are provided in the supplementary material.

To control the computational cost of historical information integration, we apply spatial average pooling to the image features extracted by the shared visual encoder $E_{\mathrm{vis}}$. We then add the corresponding temporal embedding to each retained visual token:
\begin{equation}
    M_i=
    \mathcal{P}\bigl(E_{\mathrm{vis}}(I_i)\bigr)
    +\mathbf{1}\,e_{\mathrm{time}}(\Delta t_i)^\top,
    \label{eq:visual_memory}
\end{equation}
where $\mathcal{P}$ denotes spatial pooling and $\mathbf{1}$ broadcasts the temporal embedding across visual tokens.
Unlike historical observations, current images retain their full spatial token grids and receive zero-relative-age temporal embeddings. The historical memory tokens are then concatenated with current visual, language, and proprioceptive tokens to form the vision-language backbone's input prefix.

\paragraph{Asymmetric attention for memory integration.}
We design an asymmetric attention structure to exploit historical context without allowing historical tokens to directly interfere with action generation. Within the VLM backbone, historical visual tokens interact bidirectionally with current visual, language, and proprioceptive tokens, allowing current representations to incorporate temporal context.
The flow-matching action expert attends only to these contextualized current representations, with direct access to historical tokens masked. Consequently, historical information influences action generation through its integration into the current-prefix representations, rather than through direct access to historical memory tokens. This asymmetric information flow allows the policy to exploit long-term context for navigation while preserving direct access to current visual information for precise manipulation. We denote the resulting visible contextual representations by $\mathbf{F}_t$, which condition both CANF and the action expert.

\subsection{Correlation-Aware Noise Forcing}
\label{sec:conditional_noise}


The mobile base and upper-body manipulator exhibit heterogeneous action characteristics that require coordinated control~\cite{chen2026mopa}. Such coordination motivates a more expressive source distribution for action generation. Standard flow matching typically uses isotropic Gaussian noise~\cite{lipman2022flow}, while recent approaches introduce observation-conditioned diagonal Gaussian sources~\cite{kim2026better,jia2026a2a,issachar2025conditionalprior,zuo2026deltaflow}. However, such diagonal sources leave coordination across action dimensions entirely to the flow network, whereas tightly coupled base--arm actions can benefit from a correlated source with a more suitable inductive bias. To address this, we introduce Correlation-Aware Noise Forcing (CANF), which learns an observation-conditioned full-covariance Gaussian source distribution to capture dependencies among action dimensions.

\begin{table*}[t]
\centering
\caption{
\textbf{Performance on \bench.} We report violation-free Success Rates under Fine and Coarse instructions. Average is the mean across four splits; † denotes the two-stage pipeline. Best results are bold.
}
\label{tab:main}

\footnotesize
\setlength{\tabcolsep}{5pt}
\renewcommand{\arraystretch}{1.05}

\begin{tabularx}{\textwidth}{l*{10}{>{\centering\arraybackslash}X}}
\toprule
\multirow{2}{*}{Method}
& \multicolumn{2}{c}{Seen Short $\uparrow$}
& \multicolumn{2}{c}{Seen Long $\uparrow$}
& \multicolumn{2}{c}{Unseen Short $\uparrow$}
& \multicolumn{2}{c}{Unseen Long $\uparrow$}
& \multicolumn{2}{c}{Average $\uparrow$} \\
\cmidrule(lr){2-3}
\cmidrule(lr){4-5}
\cmidrule(lr){6-7}
\cmidrule(lr){8-9}
\cmidrule(lr){10-11}
& Fine & Coarse
& Fine & Coarse
& Fine & Coarse
& Fine & Coarse
& Fine & Coarse \\
\midrule

$\pi_{0.5}$~\cite{intelligence2025pi_}
& 34.2 & 25.5 & 25.2 & 20.2 & 31.2 & 23.5 & 12.5 & 13.2 & 25.8 & 20.6 \\

GR00T N1.6~\cite{nvidia2025gr00tn16}
& 4.8 & 1.8 & 3.2 & 0.8 & 3.2 & 2.8 & 1.5 & 0.5 & 3.2 & 1.4 \\

OpenWAM~\cite{wang2026openwam}
& 13.8 & 7.5 & 4.2 & 1.8 & 10.5 & 4.5 & 2.5 & 1.2 & 7.8 & 3.8 \\

NavFoM~\cite{zhang2026embodied}
& 3.2 & 2.0 & 0.2 & 0.2 & 3.0 & 0.2 & 0.5 & 0.5 & 1.8 & 0.8 \\

MemoryVLA~\cite{shi2026memoryvla}
& 1.2 & 0.8 & 0.0 & 0.0 & 0.8 & 0.8 & 0.2 & 0.0 & 0.6 & 0.4 \\

$\mathrm{NavFoM}+\pi_{0.5}{}^{\dagger}$
& 16.5 & 13.2 & 14.5 & 7.5 & 12.0 & 6.2 & 4.8 & 2.8 & 11.9 & 7.4 \\

\midrule
\rowcolor{gray!10}
\textbf{\ours}
& \textbf{59.8} & \textbf{49.2}
& \textbf{46.5} & \textbf{37.0}
& \textbf{49.8} & \textbf{43.0}
& \textbf{26.5} & \textbf{24.8}
& \textbf{45.6} & \textbf{38.5} \\
\bottomrule
\end{tabularx}
\end{table*}

Given the contextual representation features $\mathbf{F}_t$ from ATM, CANF introduces $D=11$ learnable action-coordinate queries, each corresponding to one action dimension. Through attention with $\mathbf{F}_t$ and among themselves, these queries produce contextualized features $r_i$. Two shared projectors then predict the mean and Cholesky factor over the action horizon $H=50$:
\begin{equation}
\begin{aligned}
[\mu_{h,i},d_{h,i}] &= f_{\mathrm{pairwise}}(r_i),\\
c_{h,ij} &= f_{\mathrm{coordinate}}([r_i ~;~ r_j]), \quad i>j.
\end{aligned}
\end{equation}
The predicted parameters form a mean vector $\boldsymbol{\mu}_h\in\mathbb{R}^{D}$ and a lower-triangular Cholesky factor $\bm{\Gamma}_h\in\mathbb{R}^{D\times D}$:
\begin{equation}
    \begin{aligned}
    \boldsymbol{\mu}_h
    &= [\mu_{h,1},\mu_{h,2},\ldots,\mu_{h,D}],\\
    [\bm{\Gamma}_h]_{ij}
    &=
    \begin{cases}
    d_{h,i}, & i=j,\\
    c_{h,ij}, & i>j,\\
    0, & i<j.
    \end{cases}
    \end{aligned}
\end{equation}
where the diagonal entries are constrained to be positive. The initial action noise is then sampled as:
\begin{equation}
\mathbf{z}_h =
\boldsymbol{\mu}_h+
\bm{\Gamma}_h\boldsymbol{\epsilon}_h,
\quad
\boldsymbol{\epsilon}_h
\overset{\mathrm{iid}}{\sim}
\mathcal{N}(\mathbf{0},\mathbf{I}_D),
\label{eq:conditional_source_sample}
\end{equation}
where $\bm{\Gamma}_h$ induces the covariance matrix $\boldsymbol{\Sigma}_h=\bm{\Gamma}_h\bm{\Gamma}_h^\top$.
This formulation captures correlations among action dimensions while maintaining independent noise sampling across future timesteps. We initialize the output heads to recover a standard Gaussian source and train CANF end-to-end using the original flow matching objective.

\section{Experiment}
\label{sec:exp}

\subsection{Experimental Setup}
\label{sec:exp_setup}

\paragraph{Baselines.}
We compare \ours with NavFoM~\cite{zhang2026embodied},
originally developed for navigation, and four manipulation models:
$\pi_{0.5}$~\cite{intelligence2025pi_},
GR00T N1.6~\cite{nvidia2025gr00tn16},
OpenWAM~\cite{wang2026openwam}, and
MemoryVLA~\cite{shi2026memoryvla}.
These include VLA and world action models (WAM), with NavFoM and MemoryVLA
incorporating memory.
We also construct $\mathrm{NavFoM}+\pi_{0.5}^{\dagger}$,
a two-stage pipeline that uses NavFoM for navigation before
switching to $\pi_{0.5}$ for manipulation.
All models are adapted to \bench using our collected
demonstrations while retaining their architectural designs.
We use $\pi_{0.5}$ as the base policy for ablations of our
proposed components.

\paragraph{Evaluation Metrics.}
We primarily adopt Success Rate (SR) to evaluate task performance. 
On \bench, success requires grasping the target object and returning to the designated rest pose without any violation (prohibited collisions or excessive disturbance of non-target objects).
We report SR across four splits defined by scene familiarity (Seen/Unseen) and navigation distance (Short/Long), each evaluated with Coarse and Fine instructions. 
The average SR is computed across the four splits for the Fine and Coarse instructions. Additional stage-wise Success Rates and navigation efficiency metrics are provided in the supplementary material.
On RoboCasa365, we follow the official multi-task learning benchmark: \ours is trained on the official RoboCasa365 training data and evaluated under the official protocol. We report task-wise SR.
For real-world evaluation, we conducted 100 zero-shot trials across four indoor scenarios to assess sim-to-real transfer and flexible instruction following.

\begin{figure}[t]
    \centering
    \includegraphics[width=0.95\columnwidth]{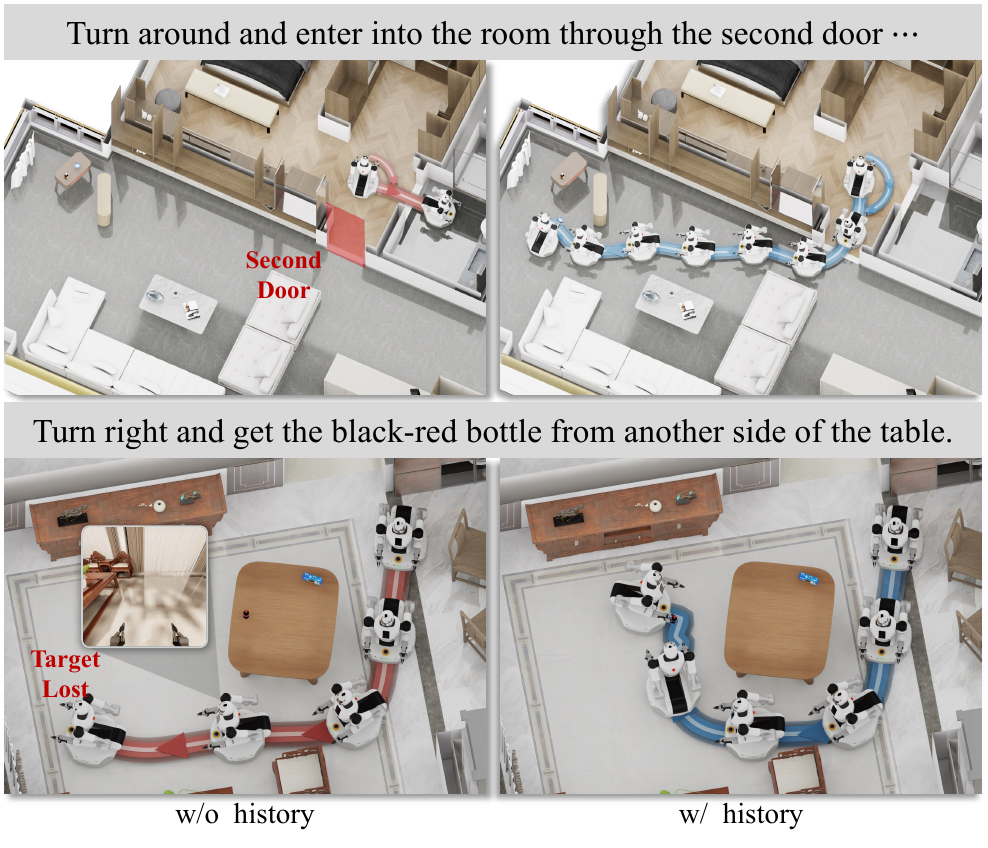}
    \caption{
        \textbf{Historical context supports instruction following and target tracking.} Rollouts without history (left, red) and with history (right, blue) illustrate the necessity of the history.
    }
    \label{fig:history}
\end{figure}
\begin{figure*}[htpb]
  \centering
  \includegraphics[width=1.\textwidth]{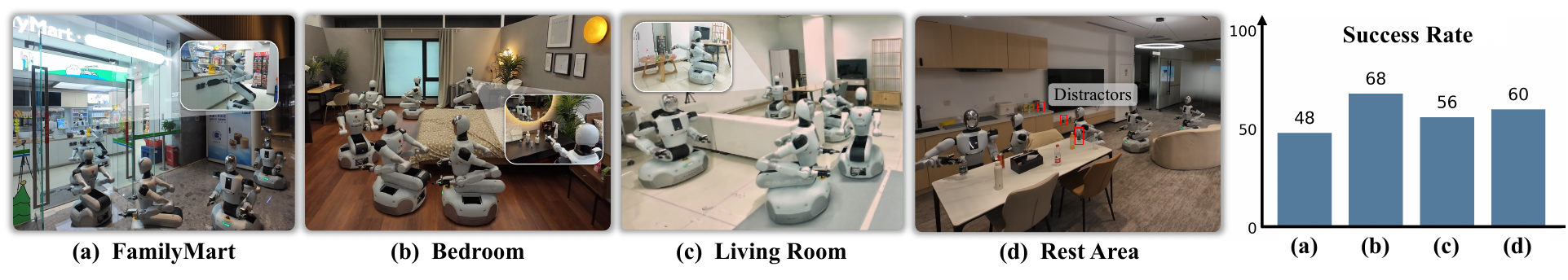}
  \vspace{-5mm}
  \caption{
    \textbf{Real-world task Success Rates across four scenes.} The robot achieves an average Success Rate of 58\%.
  }
  \label{fig:real}
  
\end{figure*}

\subsection{Evaluation on Mobile Manipulation Tasks}
\label{sec:main_results}

We evaluate \ours on \bench, in zero-shot real-world deployment, and on RoboCasa365. The first two settings examine its effectiveness in Vision-Language Navigation and Manipulation (VLNM) and flexible instruction following, while RoboCasa365 examines whether our design extends to more complex physical interaction beyond VLNM. We address four key questions:

\textbf{Q1:} Can a two-stage pipeline that switches from a navigation policy to a manipulation policy effectively complete Vision-Language Navigation and Manipulation tasks?

\textbf{Q2:} Can existing policy architectures solve Vision-Language Navigation and Manipulation when simply provided with data from both navigation and manipulation?

\textbf{Q3:} Can our unified policy follow language instructions to accomplish Vision-Language Navigation and Manipulation tasks in the real world without fine-tuning?


\textbf{Q4:} Can our model design handle not only simple grasping but also more complex mobile manipulation tasks?

\textbf{For Q1, staged execution remains insufficient.}
We construct a two-stage pipeline, $\mathrm{NavFoM}+\pi_{0.5}{}^{\dagger}$, which separately invokes NavFoM for navigation and $\pi_{0.5}$ for manipulation. Detailed settings are provided in the supplementary material.
As shown in~\Cref{tab:main}, despite leveraging specialized policies for each subtask, this pipeline achieves only 9.7\% SR, underperforming the independently adapted $\pi_{0.5}$ policy.
This limitation arises from the coordination challenges between navigation and manipulation.
In particular, successful navigation does not necessarily place the robot in a configuration suitable for subsequent manipulation, while the timing of task switching and inter-stage handoffs can disrupt the continuity of execution.
Such challenges become more pronounced in long-horizon tasks that require the robot to navigate, grasp, and return to the rest pose.
These results highlight the importance of jointly modeling navigation and manipulation within a unified policy rather than relying on explicit task decomposition.
\begin{table}[t]
\centering
\caption{
    \textbf{Success Rates (\%) on RoboCasa365.} Results cover atomic and seen/unseen compositional tasks. \ours is trained only on RoboCasa365 data following the official multi-task learning benchmark. Best results are bold.
}
\label{tab:robocasa}

\small
\setlength{\tabcolsep}{5pt}
\renewcommand{\arraystretch}{1.1}

\begin{tabularx}{\linewidth}{l*{4}{>{\centering\arraybackslash}X}}
\toprule
\multirow{2}{*}{Method}
& \multirow{2}{*}{Atomic}
& \multicolumn{2}{c}{Compositional}
& \multirow{2}{*}{Overall} \\
\cmidrule(lr){3-4}
& & Seen & Unseen & \\
\midrule

$\pi_{0.5}$~\cite{intelligence2025pi_}
& 39.6 & 7.1 & 1.2 & 16.9 \\

GR00T N1.6~\cite{nvidia2025gr00tn16}
& 51.1 & 9.4 & 1.7 & 21.9 \\

\rowcolor{gray!10}
\textbf{Nav2Manip}
& \textbf{61.0}
& \textbf{21.9}
& \textbf{12.4}
& \textbf{32.9} \\

\bottomrule
\end{tabularx}
\end{table}


\textbf{For Q2, 
effective VLNM
requires more than task-specific data.
}
We adapt NavFoM, $\pi_{0.5}$, OpenWAM, GR00T N1.6, and MemoryVLA using our VLNM demonstrations and a unified whole-body action space. These adaptations do not close the performance gap with \ours.
Historical context is essential when the appropriate action depends on instruction progress that is not observable from the current inputs. 
As illustrated in~\Cref{fig:history}, instructions such as ``enter through the second door'' require the policy to remember previously encountered doorways to track navigation progress, while ``grasp the bottle from the other side of the table'' requires retaining the target location even when it leaves the current field of view.
Without historical context, the policy may lose track of task progress or previously observed targets, leading to incorrect decisions, highlighting the necessity of historical memory for reliable long-horizon instruction following.
NavFoM and MemoryVLA already incorporate memory, yet both achieve limited performance. Their results motivate examining how history is used when navigation and manipulation are learned together: navigation requires long-term context, whereas precise manipulation relies heavily on current visual detail. ATM addresses this by integrating history into current representations while restricting the action expert’s direct access to historical tokens. The progressive ablations further support the benefits of historical context and asymmetric memory access.

\begin{table}[t]
    \centering
    \caption{
        \textbf{Ablation studies on \bench.}
        We report SR on the Unseen-Long split. \textbf{Diag} denotes a CANF variant that retains only diagonal covariance terms.
    }
    \label{tab:ablation}
    \resizebox{\linewidth}{!}{
        \begin{tabular}{ccc|cc|c}
            \toprule
            \multirow{2}{*}{CANF}
            & \multirow{2}{*}{\makecell[c]{Temporal\\Memory}}
            & \multirow{2}{*}{\makecell[c]{Asym.\\Attn.}}
            & \multicolumn{2}{c|}{Unseen Long}
            & \multirow{2}{*}{\makecell[c]{Avg. SR\\$\uparrow$}} \\
            \cmidrule(lr){4-5}
            & & & Fine & Coarse & \\
            \midrule
            \ding{55} 
            & \ding{55} 
            & \ding{55} 
            & 12.5 & 13.2 & 12.9 \\

            \checkmark
            & \ding{55} 
            & \ding{55} & 18.8 & 14.8 & 16.8 \\

            \checkmark
            & \checkmark
            & \ding{55} 
            & 20.5 & 16.8 & 18.6 \\
            
            \ \textbf{Diag}
            & \checkmark
            & \checkmark
            & 21.5
            & 19.2
            & 20.4 \\

            \rowcolor{gray!10}
            \checkmark
            & \checkmark
            & \checkmark
            & \textbf{26.5}
            & \textbf{24.8}
            & \textbf{25.6} \\
            \bottomrule
        \end{tabular}
    }
\end{table}

\textbf{For Q3, our policy enables zero-shot real-world language instruction following.}
To evaluate this capability, we directly deploy the simulation-trained policy on a real robot without additional real-world fine-tuning.
We conduct 100 trials across four distinct indoor scenarios, requiring the robot to follow instructions throughout navigation, physical grasping, and return to the rest pose.
As shown in~\Cref{fig:real}, our method achieves an overall SR of 58\%, demonstrating its ability to execute complete VLNM tasks under real-world visual and physical conditions.
These results highlight the zero-shot sim-to-real transfer capability of our unified policy and its effectiveness in following instructions throughout extended task execution.

\textbf{For Q4, our model design extends beyond simple grasping.}
We further evaluate \ours on RoboCasa365 to assess whether our model design, rather than our data, adapts to complex mobile manipulation tasks involving diverse object interactions and compositional operations.
As shown in~\Cref{tab:robocasa}, \ours achieves an overall SR of 32.9\%, compared with 16.9\% for $\pi_{0.5}$.
Notably, \ours improves SR on Compositional Seen and Unseen tasks from 7.1\% to 21.9\% and from 1.2\% to 12.4\%, respectively.
These improvements demonstrate that our model extends beyond navigation-to-grasp to support diverse and complex mobile manipulation behaviors.

\subsection{Ablation Studies}
\label{sec:ablation}

We conduct component-wise ablations on the Unseen-Long split to investigate the contributions of ATM and CANF.
As shown in~\Cref{tab:ablation}, two key findings emerge.

\textbf{(1) Effective memory requires both temporal context and selective access (ATM). }
With CANF enabled, incorporating temporal memory improves the average SR from 16.8\% to 18.6\%, highlighting the importance of historical observations for tracking the task progress.
Further introducing asymmetric attention increases SR to 25.6\%, indicating that historical information alone is insufficient.
By integrating historical context into current representations while preventing the action expert from directly attending to historical tokens, ATM balances the distinct temporal requirements of navigation and precise manipulation.


\textbf{(2) Action correlations matter for coordinated whole-body control (CANF).} Introducing CANF improves the average SR from 12.9\% to 16.8\%. More importantly, removing the off-diagonal covariance terms from CANF (Diag) reduces the average SR from 25.6\% to 20.4\%, demonstrating the importance of modeling cross-coordinate correlations for coordinated base and upper-body control. As shown in~\Cref{fig:attention}, action-coordinate queries exhibit distinct, stage-dependent attention patterns over observations, illustrating the adaptive conditioning of noise generation on visual context.

Overall, ATM and CANF jointly address the heterogeneous temporal and action-generation requirements of VLNM, improving the average SR by 12.8 percentage points over the baseline.

\section{Conclusion}
\label{sec:conclusion}

We present \ours, a unified VLA policy for Vision-Language Navigation and Manipulation (VLNM) that spans instruction-guided long-horizon navigation and physical grasping, together with \bench for evaluating complete navigation-to-grasp tasks. By integrating ATM for historical context and CANF for coordinated whole-body control, \ours improves SR by 18.8 percentage points on \bench and achieves 32.9\% SR on RoboCasa365. Furthermore, \ours demonstrates zero-shot sim-to-real transfer, enabling robots to follow diverse natural-language guidance flexibly. 
\section*{LLM Usage Statement}

OpenAI ChatGPT was used to assist with English translation
and language editing, manuscript organization and drafting,
\LaTeX{} formatting, and figure and table presentation.
It was not used to design or conduct experiments, or to
generate experimental data.
The authors reviewed and verified all AI-assisted content and
take full responsibility for the final content of this work.

\clearpage
\maketitlesupplementary


\section{Simulator}
\label{app:sim}

This section gives the details of the \ours simulator and \bench for Vision-Language Navigation and Manipulation (VLNM), extending \cref{sec:sim}.
\Cref{app:simulator} describes the simulation stack, assets, expert and data generation
(\cref{sec:sim_data}), \cref{app:benchmark} describes the benchmark episodes
(\cref{sec:bench}), and \cref{app:eval} gives the evaluation protocol.
\Cref{app:results} reports additional results for \cref{sec:main_results}, and
\cref{app:limitations} discusses limitations.
Implementation details of the policy are given in \cref{app:method}, and the real-world
deployment is described in \cref{app:real}.

\subsection{Simulator and Data Generation}
\label{app:simulator}

\begin{figure*}[t]
  \centering
  \includegraphics[width=\linewidth]{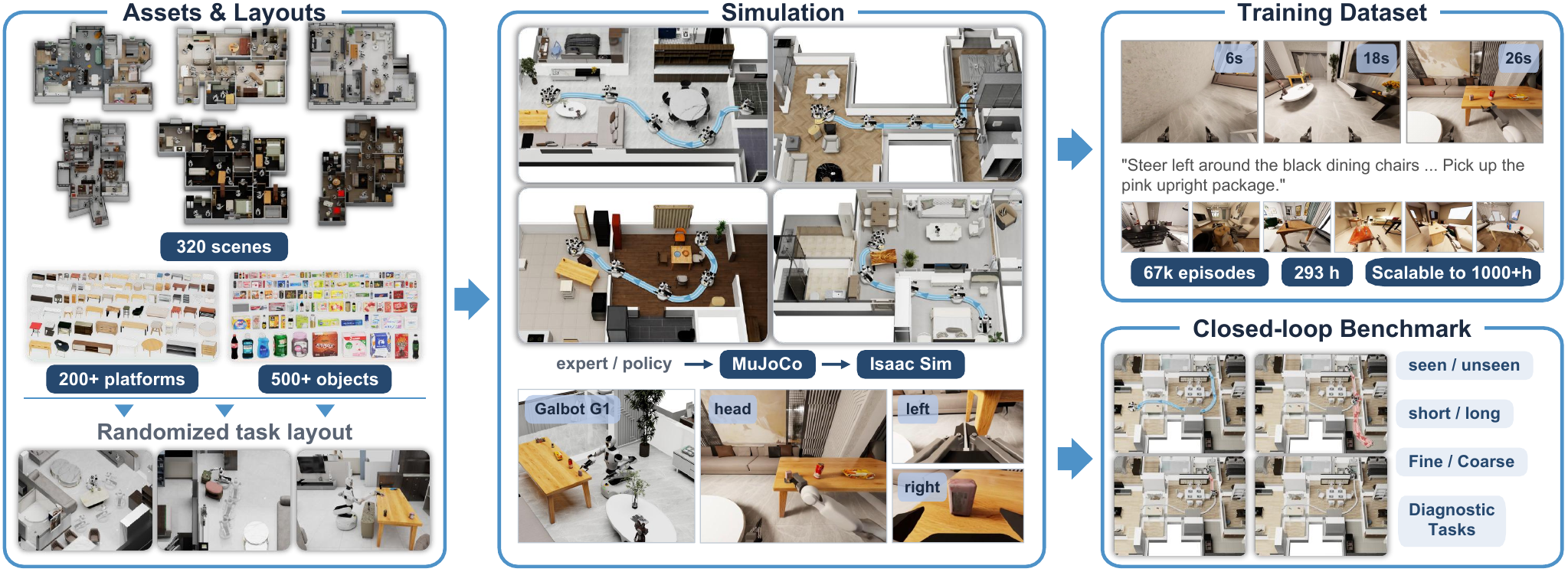}
  \caption{Overview of the \ours simulator.}
  \label{fig:app-sim-pipeline}
\end{figure*}

We first describe the simulation stack and robot model (\cref{app:sim-platform}), the
assets (\cref{app:sim-assets}) and how task layouts are randomized
(\cref{app:sim-layout}). We then present the planning-based expert
(\cref{app:sim-expert}), recovery demonstrations (\cref{app:sim-recovery}), language
annotation (\cref{app:sim-language}), and data recording and export
(\cref{app:sim-export}). \Cref{fig:app-sim-pipeline} gives an overview.

\subsubsection{Simulation Platform}
\label{app:sim-platform}

\paragraph{Physics and rendering.}
Physics is simulated with MuJoCo~\cite{todorov2012mujoco} (v3.4) at a time step of
0.5\,ms. All planning, collision checking, execution and success evaluation are done in
MuJoCo. Rendering is decoupled from physics: during execution we record a full physics
snapshot at 20\,Hz, and Isaac Sim~5.1~\cite{nvidia_isaacsim} replays these snapshots offline to render RGB images. Decoupling lets one GPU run several physics workers in
parallel with a small pool of renderers, and it guarantees that rendering never changes the physical outcome of an
episode.

\paragraph{Robot.}
We simulate the Galbot G1 with ge101in parallel-jaw grippers (\cref{tab:app-robot}). 
The base is omnidirectional and is modeled with planar $x$, $y$ and yaw joints.
The torso height is set through a five-joint leg mechanism. 
The robot has two 7-DoF arms, and all tasks use the right arm. 
Four geometric representations serve different purposes: visual meshes for rendering, collision bodies for contact dynamics, dedicated finger contact pads for grasping, and a sphere-based approximation for fast path planning. 

\paragraph{Cameras.}
The robot carries a head stereo pair and one camera on each wrist. 
Camera intrinsics and extrinsics follow the robot's URDF and were aligned to images from the physical robot.
During data collection we randomize the wrist camera position by up to $\pm$15\,mm along one axis to improve robustness to mounting differences.

\begin{table}[t]
  \centering
  \small
  \caption{Robot and simulation settings.}
  \label{tab:app-robot}
  \begin{tabular}{@{}ll@{}}
    \toprule
    Item & Setting \\
    \midrule
    Robot & Galbot G1, ge101in grippers \\
    Base & omnidirectional, planar $x$/$y$/yaw \\
    Torso & height via 5-joint leg mechanism \\
    Arms / head & 2 $\times$ 7-DoF (right arm used) / 2-DoF \\
    Head cameras & stereo RGB, 640$\times$480 \\
    Wrist cameras & left and right RGB, 400$\times$224 \\
    Physics & MuJoCo 3.4, 0.5\,ms time step \\
    Rendering & Isaac Sim 5.1, offline from snapshots \\
    Expert command rate & 40\,Hz \\
    Recording rate & 20\,Hz (state, action, images) \\
    \bottomrule
  \end{tabular}
\end{table}

\subsubsection{Assets}
\label{app:sim-assets}

\paragraph{Scenes.}
Our scene pool contains 320 furnished indoor scenes from two sources: Kujiale interior designs used in VLNVerse~\cite{lin2025vlnverse}, and residential apartment scenes generated with our own pipeline.
In this pipeline, a multimodal model takes the intended use, floor area and functional requirements of a scene, consults floor plans and interior images of similar spaces, and outputs a structured design with functional zones, walking routes and furniture layout.
An assembly program then selects 3D assets of matching size and function from an asset library and builds a USD scene with the architectural geometry, materials and lighting.
Each scene is delivered as a reloadable USD package with a semantic scene graph, a 2D occupancy map and candidate navigation points.

For each scene, a converter writes a MuJoCo model (collision proxies separated from visual meshes), a navigation mesh, obstacle bounding boxes and a 2D traversability map, while Isaac Sim renders the original USD scene.

\paragraph{Objects and platforms.}
Graspable objects come from a pool of more than 500 everyday household items (bottles, boxes, packages, toiletries, \etc). 
Target objects are placed on platforms or directly on the floor. We form a pool of more than 200 support platforms (tables, nightstands, cabinets, chairs, stools, \etc). 
Each platform has annotated support surfaces, so that objects are placed on the real seat or tabletop rather than on the bounding box of the asset.

\paragraph{Splits.}
Objects, platforms and scenes are split into train, eval-seen and eval-unseen pools (\cref{tab:app-assets}). 
Seen episodes use objects and platforms from the training pools and the 20 eval-seen scenes, which also appear in the training data; unseen episodes use the held-out pools and 20 held-out scenes. 
Each benchmark split contains 10 Kujiale and 10 residential scenes.
The training dataset (\cref{app:sim-export}) contains episodes from the 280 train-split scenes and the 20 eval-seen scenes, and from none of the eval-unseen scenes.

\begin{table}[t]
  \centering
  \small
  \caption{Asset pools and splits.}
  \label{tab:app-assets}
  \begin{tabular}{@{}lrrrr@{}}
    \toprule
    Asset & Total & Train & Eval-Seen & Eval-Unseen \\
    \midrule
    Scenes & 320 & 280 & 20 & 20 \\
    Objects & 500+ & 460+ & \multicolumn{1}{c}{(train)} & 40 \\
    Platforms & 200+ & 175+ & \multicolumn{1}{c}{(train)} & 25 \\
    \bottomrule
  \end{tabular}
\end{table}

\subsubsection{Task Layout Randomization}
\label{app:sim-layout}

Each episode starts from a randomized layout. 
We select a target platform and insert it at a free location; with probability 0.7, it is placed against a wall. 
We place 2--6 objects on the platform, chosen with category-balanced sampling. 
One is the target and the others are distractors.
The robot start pose is then sampled:
\begin{itemize}
  \item \textbf{Short horizon:} 1--3\,m from the target, usually with the target platform
  in view of the head camera.
  \item \textbf{Long horizon:} 3--20\,m from the target, often in another room. 60\% of
  the starts are sampled uniformly over angle and distance bins around the target, and the
  rest in proportion to free-space area, which spreads starts over rooms and directions.
\end{itemize}
For every layout, the expert attempts several different targets. 
In data collection, a layout is kept only if at least two different targets in it are picked successfully; this prevents a layout from containing only a single trivially reachable object.

\subsubsection{Planning-Based Expert}
\label{app:sim-expert}

The expert is a scripted planner, not a learned policy. 
It has access to privileged simulator state and produces whole-body commands at 40\,Hz.

\paragraph{Global navigation (long horizon).}
We build a traversability grid from the scene free-space map. A circular-footprint A* first proposes a route with a hard clearance of 0.30\,m and a preferred clearance of 0.55\,m. 
Each route is then checked with the rectangular robot footprint, including turns; if it fails, an SE(2) A* that plans position and heading jointly is used instead. 
The route is executed with a pure-pursuit controller (maximum 0.5\,m/s and 0.8\,rad/s, look-ahead 0.5\,m). 
Before execution we simulate the controller and reject routes that cut corners, loop, or accumulate redundant
rotation. 

\paragraph{Hand-off and approach.}
Global navigation ends at a hand-off point within 0.5\,m of the chosen stand pose, where the target is unoccluded and in front of the robot. 
From there, the remaining approach is planned and executed with the full collision model. 
While the base completes the approach, the right arm lifts at constant speed to a stow pose while the right gripper opens.

\paragraph{Stand-pose selection.}
Candidate stand poses are sampled around the target. 
A candidate is kept only if it passes all of the following checks, ordered from cheap to expensive:
(i)~it is traversable with the rectangular footprint;
(ii)~it is reachable from the current pose;
(iii)~the full-body projection of the robot is collision-free;
(iv)~inverse kinematics exists for the grasping actions;
(v)~the arm path is free of self-collision;
(vi)~the robot can retreat and stow the arm safely.
Valid candidates are ranked by approach direction (frontal approaches are preferred), route quality and grasp score. 
When the stand pose is blocked (\eg by an obstacle), the expert repositions to another side of the target. 

\paragraph{Grasp planning.}
Grasps come from an object-centric grasp library. 
Each object is assigned a shape profile (\eg tall bottle, tall box, long package, flat package, generic box) that determines top-down and side grasp candidates. 
Candidates are filtered by gripper width, tool-center-point (TCP) orientation, clearance to the platform, accessible side and IK feasibility. 
Grasp depth follows one rule for all objects.

\begin{figure*}[t]
  \centering
  \includegraphics[width=\linewidth]{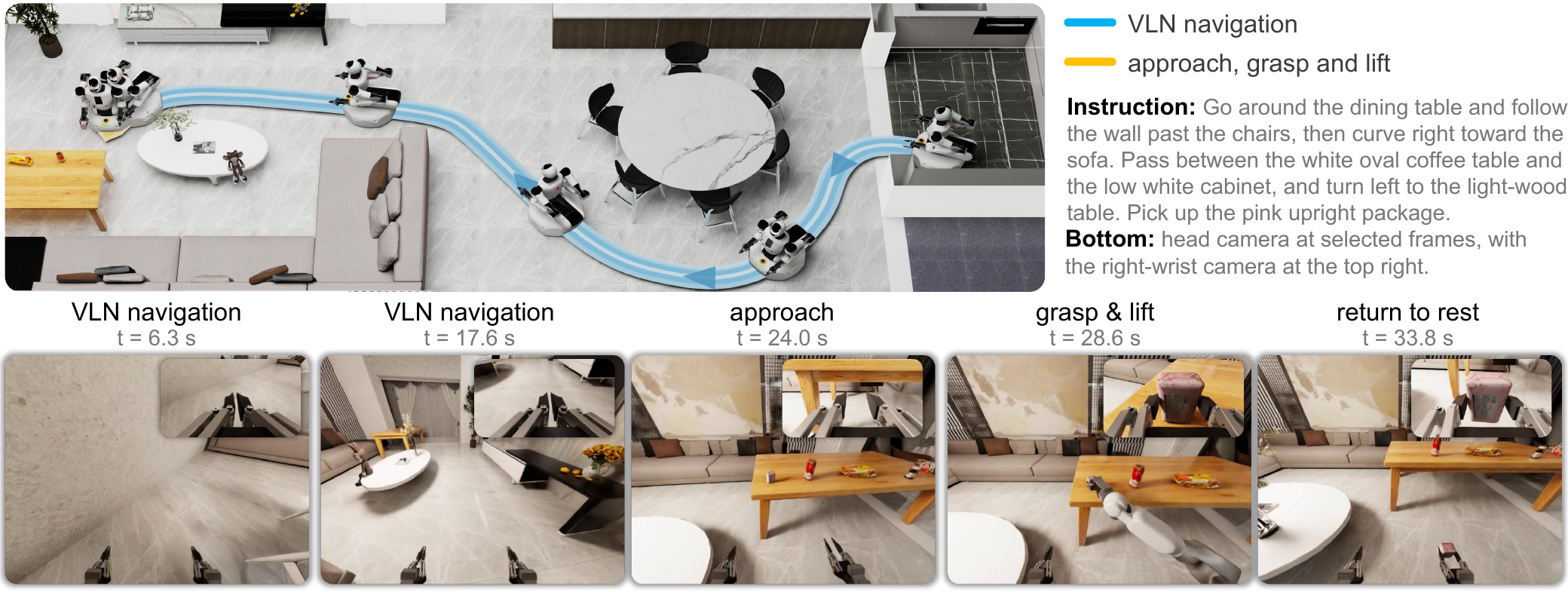}
  \caption{A long-horizon expert demonstration.}
  \label{fig:app-expert-episode}
\end{figure*}

\paragraph{Execution.}
After the base settles at the stand pose, the expert executes a fixed sequence of phases: pre-grasp, grasp, gripper closing, lift, base retreat, return to rest and torso reset. 
For high platforms the torso is raised before reaching and lowered during the reset. 
An episode succeeds if the target is held stably by both fingers, has been lifted off its support, and the right arm has returned to its rest pose. 
Episodes with any collision, a pushed non-target object, or a dropped object are discarded.
\Cref{fig:app-expert-episode} shows a long-horizon expert episode.

\subsubsection{Recovery Demonstrations}
\label{app:sim-recovery}

\begin{figure*}[t]
  \centering
  \includegraphics[width=\linewidth]{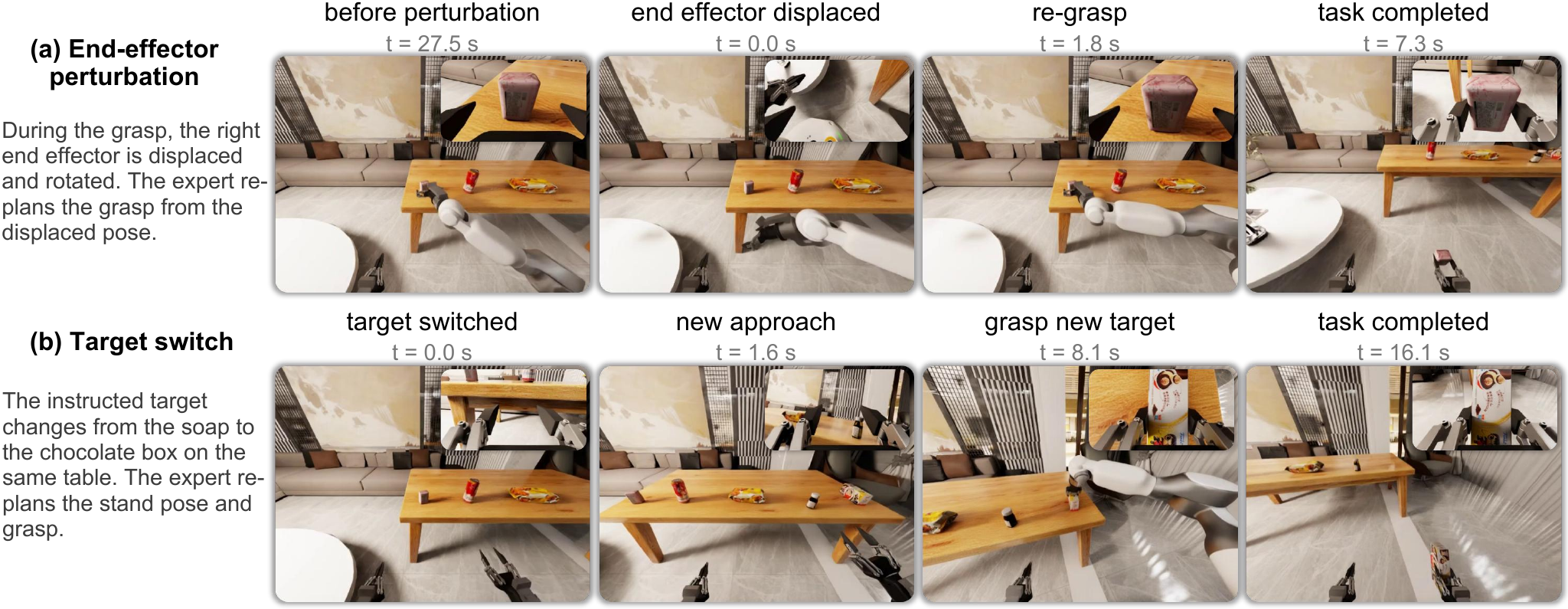}
  \caption{Recovery demonstrations branch from clean episodes.}
  \label{fig:app-recovery}
\end{figure*}

Pure expert demonstrations rarely show how to recover from mistakes, which causes a distribution shift once a learned policy deviates from them. 
We therefore branch \emph{recovery} episodes from clean episodes. 
At a random point within the grasping phases, we apply one intervention and let the expert recover and complete the task:
\begin{itemize}
  \item \textbf{End-effector perturbation:} the right end effector is displaced by 0.18--0.30\,m and rotated by 35--65$^\circ$; the expert re-plans the grasp from the perturbed pose.
  \item \textbf{Target switch:} the instructed target is replaced by another object; the expert re-plans the stand pose and grasp for the new target.
\end{itemize}
Each recovery episode records its parent episode and the parent frame at which the intervention happened, so that the parent's frames before that point can be prepended as history during training. 
\Cref{fig:app-recovery} shows both types of intervention.

\subsubsection{Language Annotation}
\label{app:sim-language}

After an episode is generated and rendered, we annotate it with a vision-language model (GPT-6.1-Terra) to obtain natural instructions in two styles:
\begin{itemize}
  \item \textbf{Fine (detailed):} the model sees head-camera frames sampled along the route, motion evidence and the geometry of the stop location, and describes the route, the landmarks and where to stop, followed by the pick command.
  \item \textbf{Coarse (compact):} a shorter, conversational request that keeps only salient navigation cues (doorways, long walks, clear turns).
\end{itemize}
In both styles, the target description comes from an appearance annotation of the object.
Instructions mention appearance attributes in addition to the category, so that the target can be told apart from same-category distractors.

\subsubsection{Recording and Export}
\label{app:sim-export}

Every successful episode is exported in the LeRobot v3.0 format at 20\,fps. 
Each frame holds the joint-space state and action (41 joints), the expert phase label, and four RGB streams (H.264).
Episode metadata includes the scene, layout, target and platform identities, the route, the start-to-target distance, and, for recovery episodes, the parent episode and intervention.

\begin{figure*}[t]
  \centering
  \includegraphics[width=\linewidth]{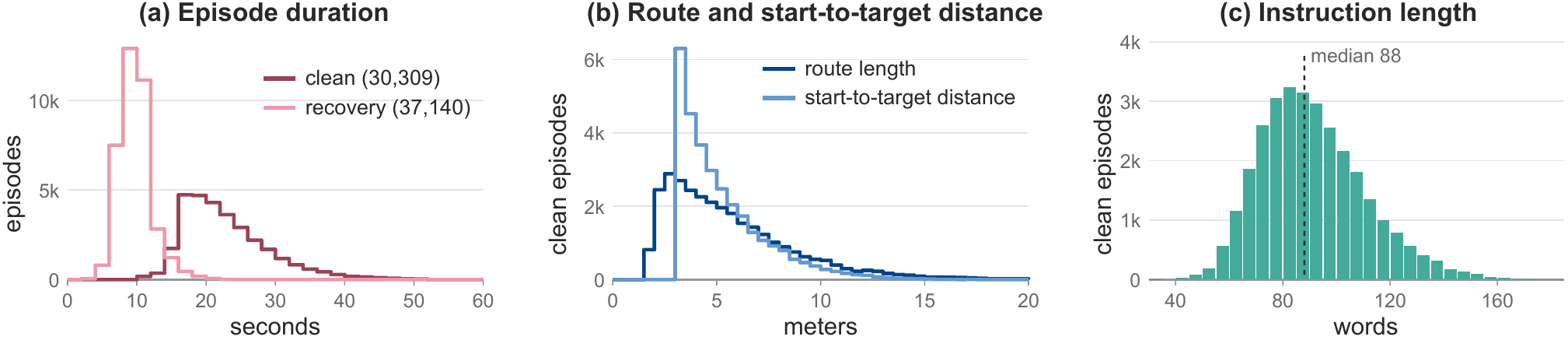}
  \caption{Statistics of the training dataset.}
  \label{fig:app-data-stats}
\end{figure*}

\paragraph{Training dataset.}
\Cref{tab:app-release} summarizes the dataset we use to train our model and the baselines in \cref{tab:main}. It contains 67,449 distinct episodes (293.4\,h, 21.1M frames), including a base long-horizon collection and a collection targeted at the benchmark's diagnostic situations (blocked stand poses, tabletop obstacles, floor objects, detours, distractor platforms, reaching over low obstacles).
\Cref{fig:app-data-stats} shows its statistics. This dataset will be publicly released together with the benchmark.

\paragraph{Scaling.}
Our simulator and data generation pipeline is capable of scaling the training data to the next level.
The above mentioned training dataset is a subset of the data we generate with the same robot model, cameras, asset pools and expert.
We have generated more than 1,000\,h of demonstrations and more can be generated.

\begin{table}[t]
  \centering
  \small
  \caption{Composition of the training dataset.}
  \label{tab:app-release}
  \begin{tabular}{@{}llrr@{}}
    \toprule
    Subset & Episode type & Episodes & Hours \\
    \midrule
    Base & clean & 13,279 & 84.1 \\
    Base & recovery: end effector & 8,695 & 19.8 \\
    Base & recovery: target switch & 10,965 & 34.3 \\
    Targeted & clean & 17,030 & 108.6 \\
    Targeted & recovery: end effector & 11,598 & 27.2 \\
    Targeted & recovery: target switch & 5,882 & 19.3 \\
    \midrule
    Total & & 67,449 & 293.4 \\
    \bottomrule
  \end{tabular}
\end{table}


\subsection{Benchmark Construction}
\label{app:benchmark}

\subsubsection{Episodes}
\label{app:bench-problem}

Each benchmark episode starts from a frozen, bit-exact simulator state: the scene, the active platforms, objects and obstacles with their poses, the robot's initial configuration and the identity of the target. 
The state is captured after the objects come to rest and before the robot moves. 
It includes the integration state, all mutable model arrays, the task context and the random-number-generator states. 

\subsubsection{Tracks, Splits and Scale}
\label{app:bench-scale}

\begin{figure*}[t]
  \centering
  \includegraphics[width=\linewidth]{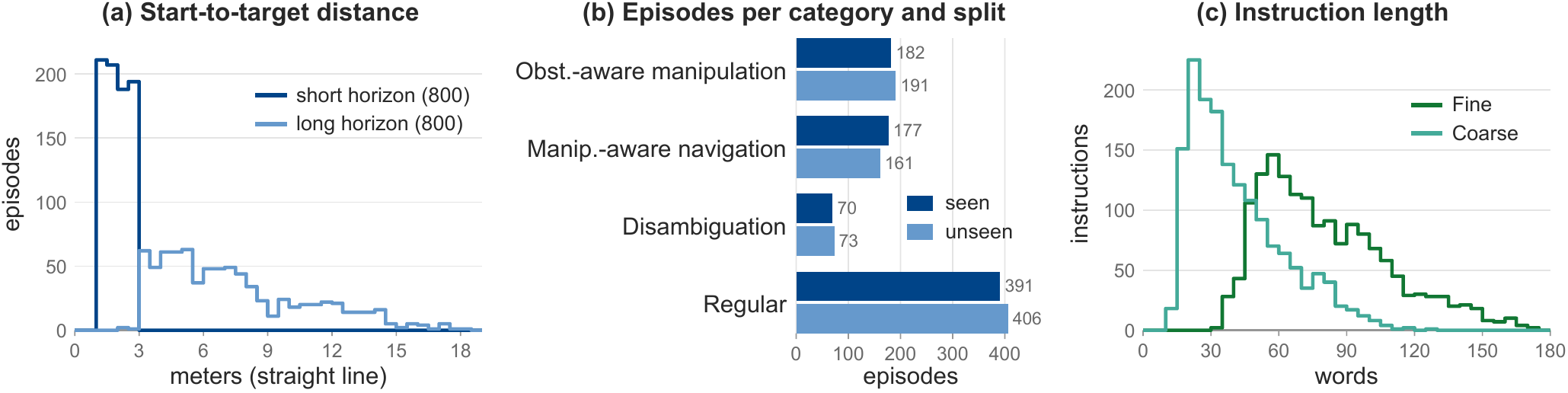}
  \caption{Statistics of \bench.}
  \label{fig:app-bench-stats}
\end{figure*}

The benchmark has 1,600 episodes: two tracks (short and long horizon) times two splits (seen and unseen), with 400 episodes each, in 40 scenes (20 seen and 20 unseen; 20 short and 20 long episodes per scene). 
The two tracks differ in navigation distance, measured as the straight-line distance from the robot base to the target: short-horizon episodes start within 3\,m of the target and have a time limit of 60\,s of simulated time; long-horizon episodes start farther away (typically 3--20\,m) and have a time limit of 120\,s.
\Cref{fig:app-bench-stats} shows the statistics of the benchmark.

\subsubsection{Diagnostic Categories}
\label{app:bench-categories}

\begin{figure*}[t]
  \centering
  \includegraphics[width=\linewidth]{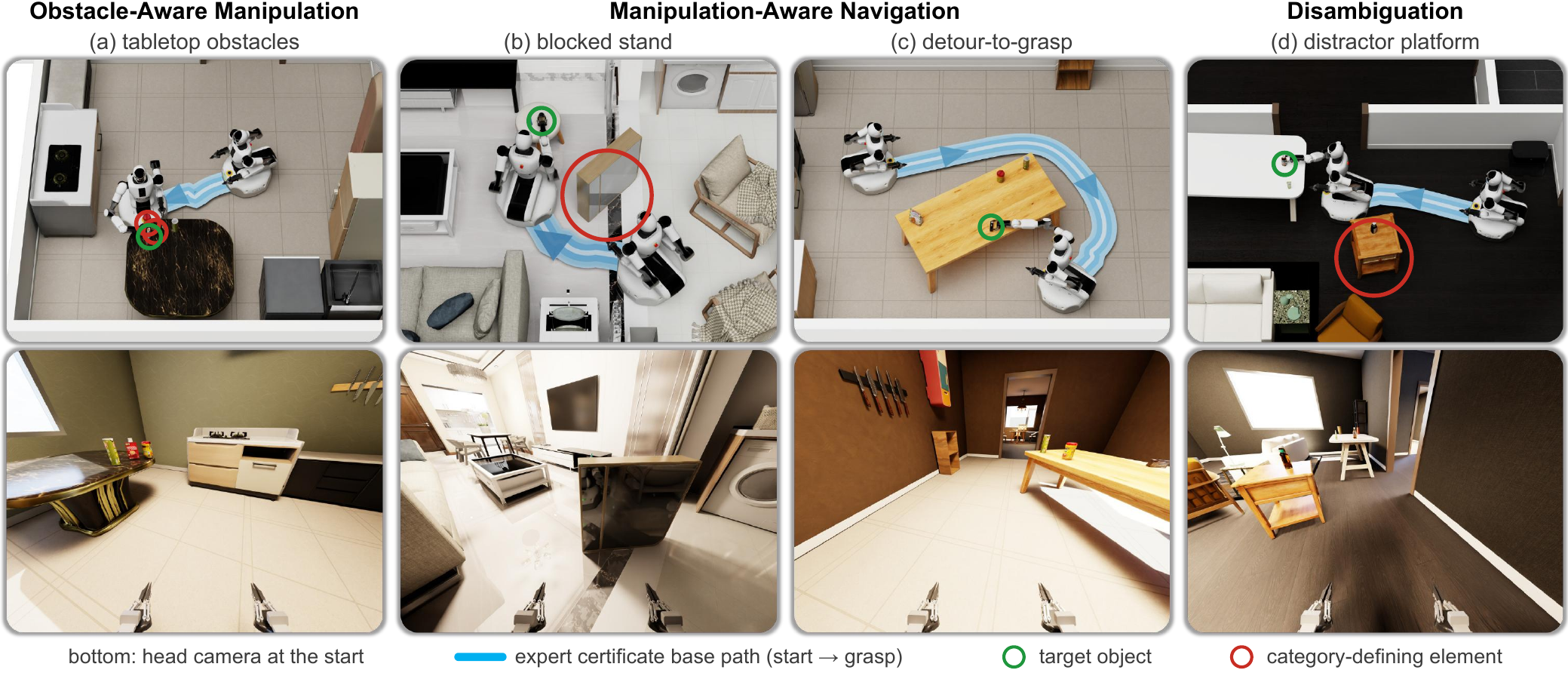}
  \caption{Examples of benchmark episodes in each diagnostic category.}
  \label{fig:app-bench-examples}
\end{figure*}

Episodes without any special difficulty are \emph{regular} episodes.
The others belong to one or more of the three diagnostic categories introduced in
\cref{sec:bench} (see \cref{fig:simulator,fig:app-bench-examples} for examples). Each category comprises several
episode types (\cref{tab:app-categories}):
\begin{itemize}
  \item \textbf{Obstacle-Aware Manipulation:} obstacles on or around the platform block the
  arm's path to the target, or a low obstacle keeps the base away from it, so the robot must
  route the arm around or over obstacles or change the grasp direction.
  \item \textbf{Manipulation-Aware Navigation:} the most natural stand pose is blocked, or the
  target can be grasped only from the side facing away from the start, so the robot must
  select a grasp-feasible base pose, repositioning or detouring around the platform if needed.
  \item \textbf{Disambiguation:} similar objects or platforms are nearby, and the robot must
  use the instruction to identify the target.
\end{itemize}
In addition, some episodes only make navigation harder: the start is moved farther away with the target out of view, the shortest route is a long detour, or the robot initially faces away from the target. 

\begin{table*}[t]
  \centering
  \small
  \begin{threeparttable}
    \caption{Diagnostic categories and episode types.}
    \label{tab:app-categories}

    \renewcommand{\arraystretch}{1.10}
    \setlength{\tabcolsep}{6pt}

    \begin{tabular*}{\textwidth}{
      @{\extracolsep{\fill}}
      >{\raggedright\arraybackslash}p{3.5cm}
      >{\raggedright\arraybackslash}p{9.0cm}
      r
      @{}
    }
      \toprule
      \textbf{Type} & \textbf{Definition} & \textbf{\#} \\
      \midrule

      \multicolumn{3}{@{}l}{\textbf{Obstacle-Aware Manipulation (373)}} \\
      \addlinespace[1pt]
      Reach-over
        & A low obstacle keeps the base away; the arm reaches over it
        & 101 \\
      Tabletop obstacles
        & Tabletop objects block the straight grasp approach
        & 97 \\
      Constrained floor object
        & Floor target within 0.3\,m of a wall or furniture
        & 100 \\
      Tabletop blockers
        & 1--3 blockers on the table; one grasp direction stays open
        & 50 \\
      Floor-target blockers
        & Floor target beside or under a table, blocker in the reach path
        & 23 \\

      \addlinespace[4pt]
      \multicolumn{3}{@{}l}{\textbf{Manipulation-Aware Navigation (338)}} \\
      \addlinespace[1pt]
      Blocked stand
        & Natural stand pose occupied; grasp from another side
        & 97 \\
      Floor obstacles
        & 1--3 floor obstacles block the natural stand pose
        & 54 \\
      Detour-to-grasp
        & Target graspable only from the side facing away from the start
        & 114 \\

      \addlinespace[4pt]
      \multicolumn{3}{@{}l}{\textbf{Disambiguation (143)}} \\
      \addlinespace[1pt]
      Distractor platform
        & A confusable platform with objects is visible at the start
        & 96 \\
      Same-category distractors
        & 1--2 same-category objects with a different appearance
        & 46 \\

      \addlinespace[4pt]
      \multicolumn{3}{@{}l}{\textit{Navigation variants (not a diagnostic category)}} \\
      \addlinespace[1pt]
      Hidden far start
        & Start moved farther away; target not visible at the start
        & 43 \\
      Long detour
        & Shortest route $\geq 1.5\times$ the straight-line distance
        & 5 \\
      Initial turn
        & Start rotated by $90^\circ$ or $180^\circ$; target not visible
        & 49 \\

      \midrule
      \textbf{Regular}
        & No diagnostic category (including 19 navigation variants)
        & 797 \\
      \bottomrule
    \end{tabular*}

    \begin{tablenotes}[flushleft]
      \footnotesize
      \item \textit{Note.}
      Counts are among the 1,600 episodes; each row counts the episodes of its type. Some episodes
      also have a secondary type in another category (\eg a hidden-far-start episode whose target
      must be grasped after a detour) and are counted in that category as well, so a category total
      can exceed the sum of its rows. In total, 51 episodes belong to two categories. Navigation variants count
      toward a category only through such a secondary type; the 19 without one are regular.
    \end{tablenotes}
  \end{threeparttable}
\end{table*}

\subsubsection{Generation and Labeling}
\label{app:bench-generation}

Regular episodes are sampled as in \cref{app:sim-layout}. 
Episodes of the other types are obtained by constructing layouts of the corresponding type (\eg adding blockers or obstacles, moving or rotating the start), and the type of every episode is verified on its frozen initial state by an automatic checker. 

\subsubsection{Solvability}
\label{app:bench-solvability}

Of the 1,600 episodes, 1,379 have an expert \emph{certificate}: a complete, successful physical execution by the expert from the frozen state with no violation. 
The remaining 221 episodes have \emph{static feasibility certificates}: a collision-free stand pose, a navigation path to it, and an IK-feasible grasp from that pose.
These episodes have no physically executed expert solution because of the limitations of the rule-based expert; 174 of them (78.7\%) are completed by at least one method of \cref{tab:main} with Fine or Coarse instructions, and 107 (48.4\%) are completed without any violation.

\subsubsection{Instructions}
\label{app:bench-instructions}

Every episode has two instructions, Fine and Coarse, produced by the annotation pipeline of \cref{app:sim-language}. 
Results for the two styles are reported separately.
For episodes without a physically executed certificate (\cref{app:bench-solvability}), the annotation input is a kinematic replay: the reference navigation path is played back, then the arm is moved to the pre-grasp configuration, and the head camera is rendered along the way.

\subsection{Evaluation Protocol}
\label{app:eval}

\subsubsection{Policy Interface}
\label{app:eval-interface}

The policy runs as a separate server. 
At every query it receives the instruction, three RGB images (head-left 640$\times$480, left and right wrist 400$\times$224) and a 22-D proprioceptive state: base velocity (3), torso (1), left arm (7), left gripper (1), right arm (7), right gripper (1) and head (2). 
It returns a chunk of 11-D actions: base increments $\Delta x$, $\Delta y$, $\Delta\theta$ in the body frame, a torso target, right-TCP translation and rotation increments, and a binary gripper command. 
The simulator executes end-effector actions with the robot's IK, and the same executor is used for all models.
Models that use history declare it and keep their own history buffer; the simulator streams the current head image at every 20\,Hz step.

\subsubsection{Closed-Loop Execution}
\label{app:eval-execution}

The control period is 0.05\,s (20\,Hz). Each action is applied once and followed by 100 physics steps. 
The policy is queried every 5 steps (synchronous inference), so inference time does not consume simulated time. 
Time limits count simulated time only.
We additionally record the response time of each policy (the wall-clock time it takes to return an action chunk) to measure its latency.



\subsubsection{Success, Violations and Outcomes}
\label{app:eval-success}

\paragraph{Task completion.}
A task is completed when the right gripper holds the target stably with both fingers, the target has been lifted off its support and held for 5 steps without slipping, and the right end effector has returned to the rest pose (tolerance 0.10\,m). 
The certificates use the same implementation.

\paragraph{Violations.}
A violation is any of the following:
\begin{itemize}
  \item a non-target object is pushed by more than 1\,cm or rotated by more than 5$^\circ$;
  \item the robot penetrates the scene by more than 1\,cm;
  \item the robot overlaps a movable object during navigation;
  \item the robot collides with itself.
\end{itemize}
Violations are recorded but do not stop the episode.
During navigation, the base is modeled as a vertical cylinder of radius 0.30\,m that slides along walls and furniture; at the first motion of the arm, torso or gripper, the robot switches once to its exact collision geometry, and the episode ends with a \emph{switch overlap} if this geometry overlaps the scene at that moment.

\paragraph{Outcomes.}
Each evaluated episode has exactly one outcome: \emph{success} (task completed without any violation), or the first failure among \emph{completed with violation}, \emph{time limit}, \emph{switch overlap}, \emph{wrong object lifted}, \emph{object dropped after lift}, or \emph{object fell off platform}.

\subsubsection{Metrics}
\label{app:eval-metrics}

All metrics use all evaluated episodes as the denominator (\cref{tab:app-metrics}). 
The primary metric is the Success Rate (SR), which counts only episodes completed without any violation; this is the Success Rate reported in \cref{tab:main} and defined in \cref{sec:exp_setup}.

\begin{table}[t]
  \centering
  \small
  \caption{Evaluation metrics.}
  \label{tab:app-metrics}
  \begin{tabular}{@{}p{0.25\linewidth}p{0.67\linewidth}@{}}
    \toprule
    Metric & Definition \\
    \midrule
    SR & task completed without any violation (primary) \\
    CR & task completed, ignoring violations \\
    SPL & SR $\times$ $\ell^\star/\max(\ell,\ell^\star)$, with $\ell$ the base path length and $\ell^\star$ the reference path length \\
    Reach 3\,m & the base came within 3\,m of the target \\
    Final grasp & the robot holds the target object at the end \\
    Violation & any violation or a switch overlap occurred \\
    Self-collision & the robot collided with itself \\
    Switch overlap & the exact geometry overlapped the scene when switching from the navigation cylinder \\
    Completion time & median simulated time of completed episodes (violations ignored) \\
    \bottomrule
  \end{tabular}
\end{table}



\subsection{Baseline Training and Evaluation}
\label{app:baselines}

\subsubsection{Training}
\label{app:baselines-train}

Every model starts from its public pre-trained weights and is fine-tuned on our simulated demonstrations.
$\pi_{0.5}$, GR00T~N1.6, MemoryVLA, NavFoM, OpenWAM, Nav2Manip and the two-stage NavFoM\,+\,$\pi_{0.5}$ are all trained on the training dataset (\cref{app:sim-export}). 
We keep each method's architecture and training recipe and change only what the task requires: the inputs, the action head, and the normalization statistics.
\Cref{tab:app-baselines} summarizes the settings. All models receive the same observations as
in evaluation (\cref{app:eval-interface}): the instruction, the current head-left,
left-wrist and right-wrist RGB images, and the robot state. They predict chunks of the
11-D action: base increments, torso target, right end-effector
translation and rotation increments, and a gripper command. Training samples are drawn at
20\,Hz from all expert phases except the settle frames. Unless stated otherwise, a model is
trained for 10k updates with a global batch of 2,048 samples (20.5M samples).

\begin{itemize}
  \item \textbf{$\pi_{0.5}$}~\cite{intelligence2025pi_}: initialized from the $\pi_{0.5}$ base model and
  fine-tuned with flow matching, with the vision encoder frozen (action chunk 50, no history). Training samples are
  re-weighted by phase (navigation 0.25, approach 0.3, grasp 0.3, post-grasp 0.15). AdamW,
  peak learning rate $10^{-4}$ with 1k warm-up steps and cosine decay to $10^{-5}$.
  \item \textbf{GR00T~N1.6}~\cite{nvidia2025gr00tn16}: the 3B model. The vision encoder and most of the
  language model are frozen; the top 4 language-model layers, the projector and the diffusion
  transformer are trained (action chunk 50, no history). Samples are drawn in their natural
  proportions. AdamW, learning rate $10^{-4}$ with 1k warm-up steps and cosine decay to zero.
  \item \textbf{OpenWAM}~\cite{wang2026openwam}: initialized from the official OpenWAM-Alpha foundation checkpoint and trained with the official joint video--action recipe ($\alpha$ configuration). Besides the
  action chunk (32 steps), the model predicts the next 8 frames of the three camera views
  (stride 4) as an auxiliary target. It uses no history frames.
  \item \textbf{MemoryVLA}~\cite{shi2026memoryvla}: initialized from the official LIBERO-100
  checkpoint and fully fine-tuned, with its memory banks (16 entries) kept unchanged
  (action chunk 50). AdamW with a constant learning rate of $2\times10^{-5}$.
  \item \textbf{NavFoM}~\cite{zhang2026embodied}: initialized from the NavFoM pre-trained model. It
  takes the three current camera views with history frames, and its MLP action head is
  changed to output $50\times11$ actions. AdamW, learning rate $10^{-4}$ with 1k warm-up steps
  and cosine decay to $10^{-5}$.
  \item \textbf{NavFoM\,+\,$\pi_{0.5}$}: two separately trained models. NavFoM is trained only on
  the instruction-following navigation segments of the clean episodes (30,309 episodes) and
  predicts 50 steps of base velocity (5k updates, global batch 2,048). $\pi_{0.5}$ is trained as
  above on all other phases (10k updates, global batch 1,024). The navigation model keeps the
  native NavFoM head-camera history sampled at 2\,Hz.
\end{itemize}

\begin{table*}[t]
  \centering
  \small
  \caption{Training settings of the evaluated methods.}
  \label{tab:app-baselines}
  \begin{tabular}{@{}lllcc@{}}
    \toprule
    Method & Initialization & Updates $\times$ batch & History & Chunk \\
    \midrule
    $\pi_{0.5}$ & $\pi_{0.5}$ base & 10k $\times$ 2,048 & -- & 50 \\
    GR00T~N1.6 & GR00T N1.6-3B & 10k $\times$ 2,048 & -- & 50 \\
    OpenWAM & OpenWAM-Alpha & 10k $\times$ 2,048 & -- & 32 \\
    MemoryVLA & LIBERO-100 & 10k $\times$ 2,048 & memory bank & 50 \\
    NavFoM & NavFoM & 10k $\times$ 2,048 & head, 2\,Hz & 50 \\
    NavFoM\,+\,$\pi_{0.5}$ & NavFoM / $\pi_{0.5}$ base & 5k $\times$ 2,048 / 10k $\times$ 1,024 & head, 2\,Hz / -- & 50 / 50 \\
    Nav2Manip & $\pi_{0.5}$ base & 20k $\times$ 1,024 & 16 frames & 50 \\
    \bottomrule
  \end{tabular}
\end{table*}

\subsubsection{Evaluation}
\label{app:baselines-eval}

All methods are evaluated on the same 1,600 episodes with both instruction sets, in the same
simulator, with the same executor, time limits and success criteria (\cref{app:eval}). Each
model runs as a policy server behind the interface of \cref{app:eval-interface}; its adapter
only converts formats (\eg joint state to end-effector pose with the robot's URDF, action
reordering) and uses the model's own normalization statistics. Every model is queried every 5
control steps (0.25\,s), and the first 5 actions of each chunk are executed, regardless of
the chunk length. Inference is synchronous, so slower models are not penalized in simulated
time. Models with history keep their own buffers, as in training; the simulator sends the
head image at every 20\,Hz step. Sampling-based models use a fixed random seed per episode,
and their numbers of denoising steps follow the official defaults (\eg 10 for OpenWAM and 4 for GR00T~N1.6).
NavFoM\,+\,$\pi_{0.5}$ hands control from NavFoM to $\pi_{0.5}$ once, when NavFoM's predicted
base velocity falls below 0.03\,m/s and 0.05\,rad/s within the next 5 steps and stays there
for the rest of the chunk, or when the whole chunk stays below 0.06\,m/s and 0.10\,rad/s.
Apart from these hand-off thresholds, which were set by hand, no parameter is tuned on the
benchmark, and we evaluate the final checkpoint of each training run.

\subsection{Full Results}
\label{app:results}

\begin{figure*}[t]
  \centering
  \includegraphics[width=\linewidth]{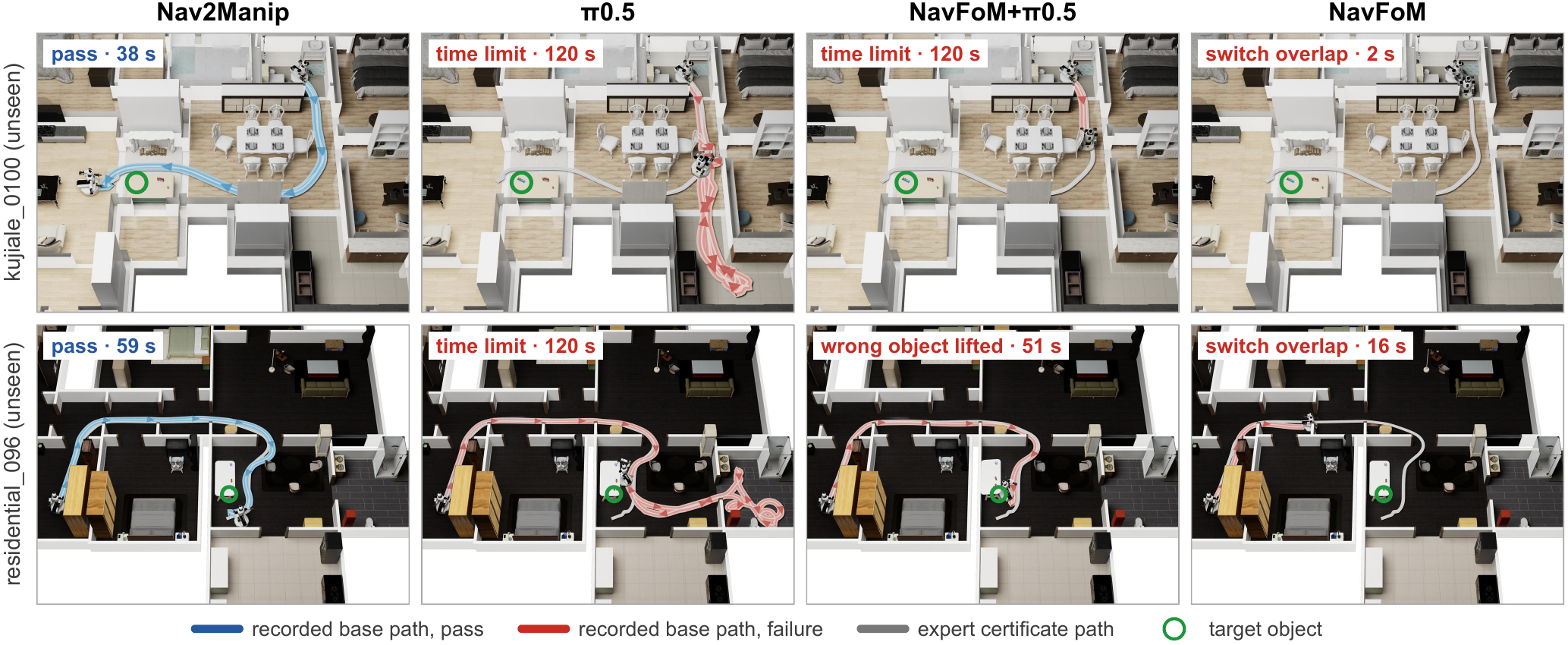}
  \caption{Qualitative evaluation rollouts.}
  \label{fig:app-rollouts}
\end{figure*}

All results below use the 1,600 episodes of the benchmark and the models of \cref{tab:main};
each cell is in percent. \Cref{fig:app-rollouts} shows qualitative evaluation rollouts.

\subsubsection{Stage-Wise Success and Efficiency}
\label{app:results-stage}

\Cref{tab:app-stage} separates navigation from manipulation. With Fine instructions,
$\pi_{0.5}$, NavFoM\,+\,$\pi_{0.5}$ and Nav2Manip bring the base within 3\,m of the target in over
87\% of the episodes, and the other models in 63--79\%. The gaps open later: Nav2Manip ends
holding the target in 68.9\% of the episodes, against 58.2\% for $\pi_{0.5}$ and 41.9\% for the
two-stage NavFoM\,+\,$\pi_{0.5}$. GR00T~N1.6, NavFoM and MemoryVLA reach the target area in
79.1\%, 69.0\% and 62.9\% of the episodes but end holding the target in only 13.6\%,
15.2\% and 7.6\%.

\begin{table*}[t]
  \centering
  \small
  \caption{Stage-wise success, efficiency and safety (\%, all 1,600 episodes). Best per column
  in bold; switch overlap and completion time are not ranked, as they depend on how often a model
  starts manipulating or completes the task. Completion time is the
  median simulated time of completed episodes, violations ignored (s).}
  \label{tab:app-stage}
  \setlength{\tabcolsep}{4.5pt}
  \begin{tabular}{@{}lrrrrrrrrr@{}}
    \toprule
    Method & Reach 3\,m\,$\uparrow$ & Final grasp\,$\uparrow$ & SR\,$\uparrow$ & CR\,$\uparrow$ & SPL\,$\uparrow$ & Violation\,$\downarrow$ & Self-coll.\,$\downarrow$ & Switch ovl. & Time (s) \\
    \midrule
    \multicolumn{10}{@{}l}{\textit{Fine instructions}} \\
    $\pi_{0.5}$ & \textbf{89.3} & 58.2 & 25.8 & 37.1 & 22.2 & 52.4 & 22.4 & 8.4 & 18.4 \\
    GR00T~N1.6 & 79.1 & 13.6 & 3.2 & 12.4 & 2.7 & 45.2 & 18.2 & 13.6 & 28.0 \\
    OpenWAM & 71.4 & 25.4 & 7.8 & 22.4 & 6.7 & 75.1 & 63.6 & 0.4 & 28.5 \\
    NavFoM & 69.0 & 15.2 & 1.8 & 13.2 & 1.5 & 82.2 & 48.4 & 15.7 & 23.2 \\
    MemoryVLA & 62.9 & 7.6 & 0.6 & 3.4 & 0.4 & 64.4 & 45.4 & 0.8 & 17.8 \\
    NavFoM\,+\,$\pi_{0.5}$ & 88.2 & 41.9 & 11.9 & 27.2 & 10.4 & 67.9 & 17.8 & 9.3 & 23.7 \\
    Nav2Manip & 87.3 & \textbf{68.9} & \textbf{45.6} & \textbf{61.8} & \textbf{40.6} & \textbf{40.3} & \textbf{11.5} & 8.9 & 19.5 \\
    \midrule
    \multicolumn{10}{@{}l}{\textit{Coarse instructions}} \\
    $\pi_{0.5}$ & \textbf{85.1} & 48.1 & 20.6 & 31.6 & 17.6 & 58.9 & 22.2 & 8.1 & 19.4 \\
    GR00T~N1.6 & 74.9 & 8.8 & 1.4 & 8.1 & 1.2 & \textbf{43.8} & 15.3 & 14.3 & 26.2 \\
    OpenWAM & 68.2 & 15.9 & 3.8 & 12.8 & 3.4 & 80.6 & 68.4 & 1.1 & 28.2 \\
    NavFoM & 68.5 & 10.0 & 0.8 & 9.2 & 0.7 & 82.9 & 51.8 & 11.6 & 22.7 \\
    MemoryVLA & 62.7 & 5.9 & 0.4 & 2.5 & 0.3 & 61.9 & 40.9 & 0.8 & 18.9 \\
    NavFoM\,+\,$\pi_{0.5}$ & 82.7 & 32.9 & 7.4 & 19.2 & 6.2 & 67.4 & 17.6 & 7.8 & 23.8 \\
    Nav2Manip & 84.4 & \textbf{56.7} & \textbf{38.5} & \textbf{52.0} & \textbf{34.5} & 45.8 & \textbf{12.5} & 6.9 & 19.1 \\
    \bottomrule
  \end{tabular}
\end{table*}

\subsubsection{Results by Diagnostic Category}
\label{app:results-category}

\Cref{tab:app-category} breaks down the results by diagnostic category
(\cref{app:bench-categories}). With Fine instructions, Manipulation-Aware Navigation is the
hardest category for $\pi_{0.5}$ and Nav2Manip. With Coarse instructions,
Obstacle-Aware Manipulation drops sharply. The drop comes mostly from floor targets: the
Coarse instructions often do not say that the target lies on the floor, and models then try
to pick the wrong object from a table. For Nav2Manip, SR on floor targets falls from 60.2\% to
10.6\%, and the share of episodes in which it lifts the wrong object rises from 4.1\% to 31.7\%.

\begin{table*}[t]
  \centering
  \small
  \caption{Results by diagnostic category (SR\,$\uparrow$ / CR\,$\uparrow$, \%; best per column in bold). Numbers of
  episodes in parentheses; episodes in two categories are counted in both.}
  \label{tab:app-category}
  \begin{tabular}{@{}lcccc@{}}
    \toprule
    Method & Regular (797) & Obst.-Aware Manip.\ (373) & Manip.-Aware Nav.\ (338) & Disambiguation (143) \\
    \midrule
    \multicolumn{5}{@{}l}{\textit{Fine instructions}} \\
    $\pi_{0.5}$ & 29.7 / 39.9 & 23.9 / 39.9 & 18.6 / 27.5 & 19.6 / 28.7 \\
    GR00T~N1.6 & 0.9 / 12.8 & 11.0 / 19.3 & 0.6 / 4.1 & 1.4 / 11.2 \\
    OpenWAM & 10.9 / 29.2 & 4.3 / 15.3 & 3.3 / 11.2 & 11.2 / 32.2 \\
    NavFoM & 2.4 / 14.7 & 1.3 / 12.6 & 0.9 / 10.1 & 0.7 / 12.6 \\
    MemoryVLA & 0.8 / 5.4 & 0.5 / 2.9 & 0.3 / 0.3 & 0.0 / 0.0 \\
    NavFoM\,+\,$\pi_{0.5}$ & 16.3 / 31.4 & 8.0 / 20.6 & 6.8 / 23.4 & 6.3 / 25.9 \\
    Nav2Manip & \textbf{49.7} / \textbf{63.4} & \textbf{42.4} / \textbf{64.9} & \textbf{36.4} / \textbf{52.4} & \textbf{49.7} / \textbf{66.4} \\
    \midrule
    \multicolumn{5}{@{}l}{\textit{Coarse instructions}} \\
    $\pi_{0.5}$ & 27.2 / 36.8 & 10.7 / 24.9 & 14.5 / 25.4 & 19.6 / 32.9 \\
    GR00T~N1.6 & 0.0 / 7.4 & 5.9 / 13.7 & 0.0 / 3.6 & 0.7 / 7.0 \\
    OpenWAM & 5.3 / 17.7 & 2.9 / 7.5 & 1.5 / 7.1 & 3.5 / 13.3 \\
    NavFoM & 1.1 / 11.2 & 0.0 / 4.8 & 0.3 / 9.2 & 1.4 / 8.4 \\
    MemoryVLA & 0.5 / 3.8 & 0.3 / 1.9 & 0.3 / 0.6 & 0.7 / 1.4 \\
    NavFoM\,+\,$\pi_{0.5}$ & 11.0 / 21.8 & 2.1 / 14.7 & 3.8 / 15.1 & 7.0 / 23.8 \\
    Nav2Manip & \textbf{47.9} / \textbf{58.7} & \textbf{22.0} / \textbf{41.3} & \textbf{30.2} / \textbf{44.1} & \textbf{44.1} / \textbf{65.7} \\
    \bottomrule
  \end{tabular}
\end{table*}

\subsubsection{Failure Outcomes}
\label{app:results-failures}

\Cref{tab:app-failures} gives the distribution of episode outcomes. Running out of time is the
most common failure for all models. It usually means the robot did not find the target or
could not reach a usable stand pose. The two-stage NavFoM\,+\,$\pi_{0.5}$ lifts the wrong
object in 16.7\% of the episodes, three times as often as Nav2Manip. NavFoM and GR00T~N1.6
end 15.7\% and 13.6\% of the episodes with a switch overlap: they drive too close to
furniture before starting to manipulate.

\begin{table*}[t]
  \centering
  \small
  \caption{Outcome distribution with Fine instructions (\%, all 1,600 episodes; each row
  sums to 100 up to rounding). Success and completed with violation together form CR. The
  Success and Switch overlap columns equal the SR and Switch ovl.\ columns of \cref{tab:app-stage}.}
  \label{tab:app-failures}
  \begin{tabular}{@{}lrrrrrrr@{}}
    \toprule
    Method & Success\,$\uparrow$ & Compl.\ w/ viol. & Time limit & Switch overlap & Wrong object & Dropped & Fell off \\
    \midrule
    $\pi_{0.5}$ & 25.8 & 11.3 & 37.2 & 8.4 & 7.8 & 8.8 & 0.8 \\
    GR00T~N1.6 & 3.2 & 9.2 & 69.1 & 13.6 & 3.7 & 0.9 & 0.3 \\
    OpenWAM & 7.8 & 14.7 & 66.9 & 0.4 & 6.2 & 1.1 & 2.8 \\
    NavFoM & 1.8 & 11.5 & 54.9 & 15.7 & 14.8 & 0.8 & 0.6 \\
    MemoryVLA & 0.6 & 2.9 & 85.4 & 0.8 & 6.7 & 2.9 & 0.8 \\
    NavFoM\,+\,$\pi_{0.5}$ & 11.9 & 15.2 & 41.2 & 9.3 & 16.7 & 4.4 & 1.1 \\
    Nav2Manip & 45.6 & 16.2 & 21.8 & 8.9 & 5.3 & 1.8 & 0.4 \\
    \bottomrule
  \end{tabular}
\end{table*}

\subsubsection{Comparison with an Agentic System}
\label{app:results-rax}

We also evaluate RAX~\cite{huang2026scaling},
an agentic system in which coding agents explore the environment online, write a control
program, and submit it for evaluation. We follow its simulation protocol on \bench:
\begin{itemize}
  \item \textbf{Exploration.} Four Codex agents (GPT-6.1-Sol, high reasoning effort) share one workspace and four simulator
  instances. They work through seen-split long-horizon benchmark episodes one after another,
  either issuing every action chunk themselves or running their current program, and after
  each episode they read its outcome (success, violation and failure reason). They are also
  given the robot model (URDF, forward and inverse kinematics), the head-camera parameters, a
  self-collision checker, and seven head-camera images of completed seen episodes. They used
  30 of a budget of 32 exploration episodes, 17.9 hours of wall-clock time in total, before
  submitting a program.
  \item \textbf{Program.} At test time the submitted program runs alone. It decides from the
  instruction, the RGB images and the proprioceptive state, and calls a Gemini
  vision-language model (Gemini-4-Argon) through a remote API, about once per query.
  \item \textbf{Test.} The frozen program is evaluated once, without retries, on 50 unseen
  long-horizon episodes sampled with a fixed seed (13 regular and 37 in at least one
  diagnostic category), with the Fine and Coarse instructions of the benchmark.
\end{itemize}
Its execution protocol differs from that of \cref{app:eval-execution}. The program is queried every
20 control steps (1\,s) and all 20 actions of a chunk are executed. A self-collision precheck
replaces any command whose arm path would hit the robot itself with holding the current pose, so
self-collisions are filtered out before they happen. Each episode has a wall-clock limit of
5,400\,s.

\Cref{tab:app-rax} compares RAX with the models of \cref{tab:main} on the same 50 episodes and
instructions. RAX reaches 42.0\% SR with Fine and 30.0\% with Coarse instructions, against
30.0\% and 26.0\% for Nav2Manip. On 50 episodes this difference is not significant: with Fine
instructions, 14 episodes are solved only by RAX and 8 only by Nav2Manip, and with Coarse instructions 12 and 10. The higher success rate also
comes at two costs that the learned policies do not pay:
\begin{itemize}
  \item \textbf{Exploration in the test environment.} Before testing, RAX practices in the
  benchmark's own simulator, on benchmark episodes, with the evaluator's outcome after each
  episode. The learned policies are trained only on offline demonstrations, never interact
  with the benchmark before evaluation, and are not tuned on it.
  \item \textbf{Latency.} The median response time of RAX is 10.7\,s per query (90th
  percentile 16.3\,s), almost all of it spent in the calls to the remote vision-language
  model, and one episode takes 41 minutes of wall-clock time (median) for at most 120\,s of
  simulated time. Nav2Manip responds in 0.36\,s and the other models in 0.10--0.24\,s, while
  being queried four times as often. RAX can be evaluated here only because the simulator
  pauses during inference (\cref{app:eval-execution}); a real robot would have to stand still
  for about 10\,s after every second of motion.
\end{itemize}

\begin{table}[t]
  \centering
  \small
  \caption{RAX and the models of \cref{tab:main} on the same 50 unseen long-horizon episodes
  (SR / CR, \%). Query: control interval between two policy queries. Resp.: median
  round-trip time per query measured by the evaluator, including data transfer and server-side
  preprocessing. Bold: best among the learned policies.
  RAX explored 30 seen-split benchmark episodes (17.9\,h) before testing; the models did not
  interact with the benchmark before evaluation.}
  \label{tab:app-rax}
  \setlength{\tabcolsep}{4pt}
  \begin{tabular}{@{}lccrr@{}}
    \toprule
    Method & Fine\,$\uparrow$ & Coarse\,$\uparrow$ & Query (s) & Resp. (s)\,$\downarrow$ \\
    \midrule
    $\pi_{0.5}$ & 20.0 / 24.0 & 14.0 / 20.0 & 0.25 & 0.20 \\
    GR00T~N1.6 & 2.0 / 6.0 & 2.0 / 2.0 & 0.25 & \textbf{0.10} \\
    OpenWAM & 0.0 / 8.0 & 2.0 / 8.0 & 0.25 & 0.19 \\
    NavFoM & 0.0 / 2.0 & 0.0 / 0.0 & 0.25 & 0.24 \\
    MemoryVLA & 0.0 / 0.0 & 0.0 / 0.0 & 0.25 & 0.22 \\
    NavFoM\,+\,$\pi_{0.5}$ & 2.0 / 12.0 & 4.0 / 8.0 & 0.25 & 0.21 \\
    Nav2Manip & \textbf{30.0} / \textbf{42.0} & \textbf{26.0} / \textbf{32.0} & 0.25 & 0.36 \\
    \midrule
    RAX (agentic) & 42.0 / 52.0 & 30.0 / 40.0 & 1.00 & 10.7 \\
    \bottomrule
  \end{tabular}
\end{table}

\subsection{Limitations of the Simulator and Benchmark}
\label{app:limitations}

\ours brings vision-language navigation and physical manipulation together in a single, physically grounded framework. 
It enables scalable data generation and end-to-end evaluation for VLNM tasks. 
Nevertheless, the current version leaves several directions open:

\begin{itemize}
  \item \textbf{Task scope.} Only single-arm pick-up from platforms or the floor is covered.
  Placing and other manipulation skills are not, nor are long-horizon tasks that chain
  several stages across the whole home (\eg navigate, pick, navigate, place).
  \item \textbf{Rule-based expert.} Both the training data and the benchmark certificates
  come from a rule-based, planning expert. Training episodes are kept only when the planner
  succeeds, which bounds the difficulty of the layouts, and the 221 benchmark episodes it
  cannot solve have no physically executed certificate. The demonstrations also move the base
  and the arm largely one after the other, with little coordinated, simultaneous whole-body
  motion, limiting the data quality.
  \item \textbf{Single embodiment.} Only the Galbot G1 is simulated. Humanoids and other
  embodiments, which pose harder but more promising whole-body control problems, are not yet supported.
  \item \textbf{Step-by-step navigation instructions.} Navigation still relies on
  instructions that describe the route step by step (turns, landmarks and where to stop),
  and even the Coarse style keeps salient route cues. This differs from everyday requests to a home robot, which usually name only the goal (\eg ``pick up the red mug in the kitchen'').
\end{itemize}

\section{Method Details}
\label{app:method}

This section gives the implementation details of the VLNM policy described in \cref{sec:method}.
\Cref{tab:app-method} summarizes the hyperparameters.

\subsection{Architecture}
\label{app:method-arch}

\ours builds on $\pi_{0.5}$~\cite{intelligence2025pi_}: a PaliGemma vision--language backbone
(SigLIP vision encoder and the 18-layer Gemma-2B language model) and a Gemma-300M flow-matching
action expert, both initialized from the $\pi_{0.5}$ base weights.
The inputs are those of \cref{app:eval-interface}: the instruction, the current head-left,
left-wrist and right-wrist RGB images, and the robot state.
Each image is resized to $224\times224$ and encoded into a $16\times16$ grid of 256 tokens.
As in $\pi_{0.5}$, the robot state is discretized into text tokens and placed after the
instruction; the text part of the prefix holds at most 500 tokens.
The policy predicts a chunk of $H=50$ actions (2.5\,s at 20\,Hz) in the 11-D action space of
\cref{app:eval-interface}. Each action dimension is normalized with its 1st and 99th
percentiles over the training data.

\begin{table}[t]
  \centering
  \small
  \caption{Hyperparameters of \ours.}
  \label{tab:app-method}
  \begin{tabular}{@{}ll@{}}
    \toprule
    Setting & Value \\
    \midrule
    Initialization & $\pi_{0.5}$ base \\
    Action chunk $H$ & 50 \\
    Action dimensions $D$ & 11 \\
    Current images & 3 views, $224^2$, 256 tokens each \\
    History images $N$ & 16, head-left, evenly spaced \\
    History pooling & $4\times4$ (16 tokens per image) \\
    $T_{\min}$ / $T_{\max}$ / $L$ & 0.1\,s / 30\,s / 16 \\
    Time adaptor & MLP 34--256--2,048, zero-init. \\
    State-token dropout & 0.15 per sample \\
    CANF queries / blocks & 11 / 4 \\
    CANF width & 512 \\
    CANF bounds ($\mu$ / $d$ / $c$) & $1.5$ / $[0.70,1.42]$ / $0.1$ \\
    Optimizer & AdamW, $\beta=(0.9,0.95)$ \\
    Gradient clipping & 1.0 \\
    Learning rate & $10^{-4}$, cosine to $10^{-5}$ \\
    Warm-up steps & 1k \\
    Updates $\times$ batch & 20k $\times$ 1,024 \\
    Frozen modules & vision encoder \\
    Denoising steps & 10 \\
    \bottomrule
  \end{tabular}
\end{table}

\subsection{Asymmetric Temporal Memory}
\label{app:method-atm}

\paragraph{History sampling.}
The memory holds up to $N=16$ head-left images. They are chosen from all earlier frames of the
episode (20\,Hz) at evenly spaced indices from the first frame to the latest one; an episode
with fewer earlier frames uses all of them. Training and inference use the same rule; at
inference the policy keeps its own buffer of past head images.

\paragraph{Time encoding.}
Ages are measured in seconds and clipped at $T_{\max}=30$\,s. We use $L=16$ periods starting
from $T_{\min}=0.1$\,s (\cref{eq:time_periods}), so $\gamma(\Delta t_i)$ in
\cref{eq:time_input_features} has $2+2L=34$ dimensions. The adaptor is a two-layer MLP
(34 $\to$ 256 $\to$ 2,048, SiLU activation) whose output matches the width of the visual tokens.
Its output layer is initialized to zero, so training starts from the unmodified $\pi_{0.5}$
image tokens.

\paragraph{Pooling.}
$\mathcal{P}$ in \cref{eq:visual_memory} is a $4\times4$ average pooling over the token grid, which
reduces a historical image from 256 to 16 tokens. The full memory of 16 images therefore adds
256 tokens to the prefix, the same as one current image.

\paragraph{Attention masks.}
All prefix tokens, including the memory tokens, attend to each other bidirectionally in every
backbone layer. In every layer of the action expert, the keys and values of the memory tokens
are removed from the attention mask, so the action tokens attend only to the current images,
the instruction and the state. CANF uses the same mask. During training, the state tokens of a
sample are hidden from all queries with probability 0.15, which keeps the policy from relying
on the state alone.

\subsection{Correlation-Aware Noise Forcing}
\label{app:method-canf}

\paragraph{Network.}
CANF has $D=11$ learnable query vectors of width 512 (initialized from
$\mathcal{N}(0,0.02^2)$), followed by 4 transformer blocks (8 query heads of dimension 256, one
key--value head, feed-forward width 2,048). The four blocks are paired in order with the last
four of the 18 backbone layers (layers 15--18): each block attends jointly to the 11 queries and
to the cached keys and values of its backbone layer, with the attention mask of
\cref{app:method-atm}. CANF thus reuses the prefix cache of the
action expert and adds no forward pass of the backbone; gradients flow into the cached keys and
values.

\paragraph{Output heads.}
A linear head maps each query feature $r_i$ to $2H$ values, the mean and the diagonal entry of
the Cholesky factor for each of the $H=50$ steps. A second linear head maps each of the 55
concatenated pairs $[r_i;r_j]$, $i>j$, to the $H$ off-diagonal entries. The outputs are
bounded as
\begin{equation}
  \begin{aligned}
    \mu_{h,i} &= 1.5\tanh(\cdot),\\
    d_{h,i} &= \exp\bigl(0.35\tanh(\cdot)\bigr)\in[0.70,1.42],\\
    c_{h,ij} &= 0.1\tanh(\cdot),
  \end{aligned}
\end{equation}
in units of the normalized action. The weights and biases of both heads are initialized to
zero, which gives $\boldsymbol{\mu}_h=\mathbf{0}$ and $\bm{\Gamma}_h=\mathbf{I}$, the standard
Gaussian source of $\pi_{0.5}$.

\paragraph{Flow matching.}
With action chunk $\mathbf{a}$ and source sample $\mathbf{z}$ from
\cref{eq:conditional_source_sample}, the training input is
$\mathbf{x}_\tau=\tau\mathbf{z}+(1-\tau)\mathbf{a}$ and the action expert regresses the
velocity $\mathbf{z}-\mathbf{a}$ with a mean-squared error. As in $\pi_{0.5}$, $\tau$ is drawn
from $\mathrm{Beta}(1.5,1)$ and rescaled to $[0.001,1]$. The gradient of this loss is the only
training signal of CANF; it reaches CANF through $\mathbf{z}$. At inference, the action chunk is
obtained by integrating from $\tau=1$ to $\tau=0$ with 10 Euler steps.

\subsection{Training and Inference}
\label{app:method-train}

\ours is trained on the training dataset of \cref{app:sim-export}. Training samples
are drawn at 20\,Hz from all expert phases except the settle frames and re-weighted by phase
(navigation 0.25, approach 0.3, grasp 0.3, post-grasp 0.15), as for $\pi_{0.5}$.
All parameters except the vision encoder are trained.
We use AdamW ($\beta_1=0.9$, $\beta_2=0.95$, $\epsilon=10^{-8}$, weight decay $10^{-10}$) with
gradient clipping at norm 1.0. The learning rate rises linearly to $10^{-4}$ over 1k steps and
then follows a cosine decay to $10^{-5}$ at the last step. We train for 20k updates with a
global batch of 1,024 samples in bfloat16 on 128 accelerators (8 nodes).
Evaluation follows \cref{app:baselines-eval}: the policy is queried every 5 control steps and
the first 5 actions of each chunk are executed.

\subsection{Ablation Settings}
\label{app:method-ablation}

The ablations of \cref{tab:ablation} use $\pi_{0.5}$ as the base policy and add the components
one at a time. The variants use the inputs, action space and optimizer of
\cref{app:method-train}. All variants are evaluated on the 400 Unseen-Long episodes with both instruction sets, under the protocol of
\cref{app:baselines-eval}.
\begin{itemize}
  \item \textbf{No component}: the $\pi_{0.5}$ baseline of \cref{tab:main}.
  \item \textbf{CANF}: no history images, so the prefix contains only the current images, the
  instruction and the state; CANF as in \cref{app:method-canf}.
  \item \textbf{CANF + temporal memory}: the 16 time-aware memory images of
  \cref{app:method-atm} are added to the prefix, and the action expert attends to them
  directly in every layer. CANF keeps the mask of \cref{app:method-atm}.
  \item \textbf{Diag}: the full model with a diagonal Cholesky factor; the pair head is
  removed, so CANF predicts only $\boldsymbol{\mu}_h$ and the diagonal entries $d_{h,i}$.
  \item \textbf{Full model}: \ours as evaluated in \cref{tab:main}.
\end{itemize}

\subsection{Evaluation Setting on RoboCasa365}
\label{app:method-robocasa}

For \cref{tab:robocasa}, \ours is trained from the $\pi_{0.5}$ base weights on the official
RoboCasa365 training data only, with the original task instructions and the official
hierarchical dataset sampler of the multi-task learning benchmark. The architecture is that of
\cref{app:method-arch,app:method-atm,app:method-canf}, adapted to the RoboCasa robot as follows.
\begin{itemize}
  \item \textbf{Inputs.} The left agent-view, eye-in-hand and right agent-view images
  ($224\times224$) and the robot state, discretized into text tokens as in
  \cref{app:method-arch}. State tokens are not dropped during training.
  \item \textbf{Actions.} Chunks of $H=50$ steps at 20\,Hz in the 12-D RoboCasa action space,
  normalized with the 1st and 99th percentiles; CANF accordingly has $D=12$ queries.
  \item \textbf{Memory.} Up to $N=32$ earlier left agent-view images. The first frame and the most recent earlier frame are always kept; the remaining slots are filled by sampling without replacement
  with a weight that decays exponentially with the age of the frame, plus a small floor, following
  NavFoM~\cite{zhang2026embodied}. History images are pooled with a $2\times2$ kernel
  (64 tokens per image) and ages are clipped at $T_{\max}=200$\,s. As in
  \cref{app:method-atm}, the action expert does not attend to the memory tokens.
  \item \textbf{Training.} AdamW with the settings of \cref{app:method-train}. The learning rate
  rises linearly to $10^{-4}$ over 500 steps and then follows a cosine decay towards $10^{-5}$
  over a 20k-step schedule; we evaluate the checkpoint after 10k updates. The global batch is
  576 samples on 64 accelerators (4 nodes) in bfloat16, and the vision encoder is frozen.
\end{itemize}
Evaluation follows the official protocol: 50 tasks (18 atomic, 16 seen compositional and 16
unseen compositional), 50 episodes each, 2,500 episodes in total. \Cref{tab:robocasa} reports
the success rate over the episodes of each group and over all 2,500 episodes.

\section{Real-World Deployment}
\label{app:real}

This section gives the details of the zero-shot real-world experiments of \cref{sec:main_results}
(\cref{fig:real}). The policy is trained only on simulated data and is deployed on the physical
robot without real-world fine-tuning.

\subsection{Deployment System}
\label{app:real-system}

\begin{figure}[t]
  \centering
  \includegraphics[width=\linewidth]{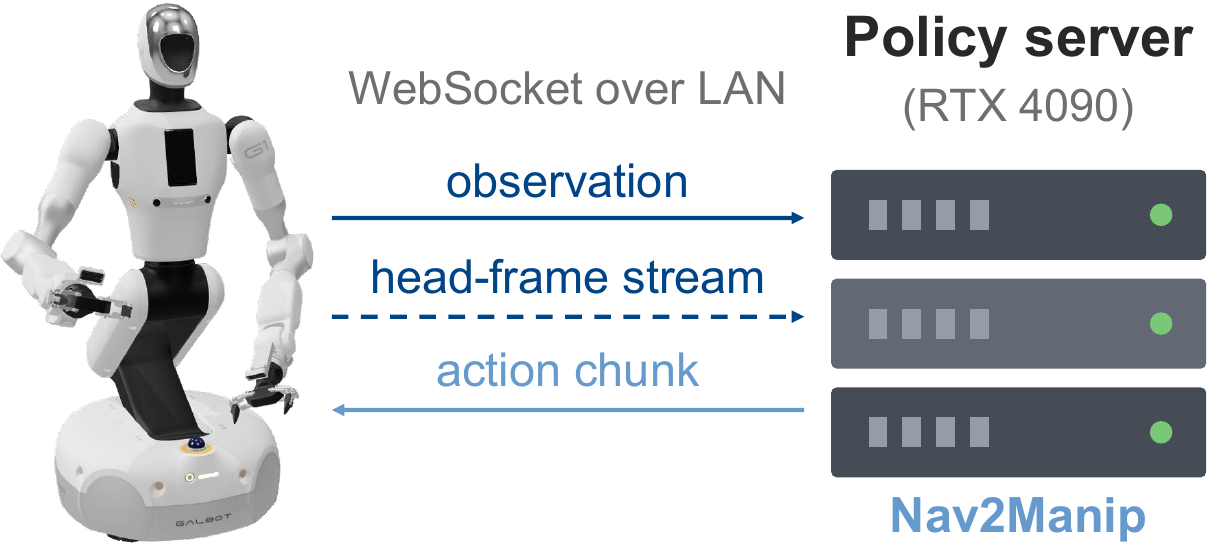}
  \caption{Real-world deployment.}
  \label{fig:app-realdeploy}
\end{figure}

We deploy the policy on a physical Galbot G1, the robot simulated in \ours
(\cref{app:simulator}), with the same three cameras: the left image of the head stereo camera and
the two wrist cameras.
The policy runs on an off-board workstation with one NVIDIA RTX 4090 and communicates with a
client on the robot over the local network, as in \cref{fig:app-realdeploy}. The client prepares the images and the 22-D
joint-space state as in simulation (\cref{app:eval-interface}), converts the predicted actions
into robot commands, and handles safety monitoring and recording. The head camera is streamed to
the server continuously, and the server keeps the history of each episode and selects the 16
history images as in training (\cref{app:method-atm}).

\paragraph{Action execution.}
The end-effector increments of each predicted chunk are converted into right-arm joint targets
with TRAC-IK, the torso target into torso joint targets, and the base increments into velocity
commands; the joint trajectory is then retimed under velocity and acceleration limits.
Inference is asynchronous: the robot keeps executing the current chunk while the next one is
computed, and the new chunk replaces the unexecuted part of the previous one. Model inference takes
0.21\,s per query on the server, and the robot replans about every 1.1\,s.

\subsection{Scenes and Tasks}
\label{app:real-tasks}

We quantitatively evaluate \ours in four indoor scenes: a convenience store, a bedroom, a living room, and a rest area, which include typical indoor scenes (\cref{fig:real}). In each trial, the start position is chosen at random in the scene, and the robot receives a human-written instruction in either the Fine or the Coarse style (\cref{app:sim-language}). A trial ends on task completion, on a clear failure or for safety. A trial counts as a success when the robot follows the instruction to the target, grasps it, and returns to the rest pose. We run 100 trials over the four scenes, 25 trials for each.

\section*{LLM Usage Statement}

OpenAI ChatGPT was used to assist with English translation,
language editing, manuscript organization and drafting,
and \LaTeX{} formatting. Anthropic Claude was used to assist
with the creation and editing of supplementary videos,
as well as the design and refinement of figures and tables.
Additionally, OpenAI GPT models were employed to generate
natural-language instruction annotations for simulated
training data, as detailed in the supplementary material.
The authors reviewed and verified all AI-assisted content
and take full responsibility for the final manuscript
and experimental results.



\clearpage
{
    \small
    \bibliographystyle{ieeenat_fullname}
    \bibliography{main}
}

\end{document}